\documentclass[10pt,twocolumn,letterpaper]{article}

\usepackage[pagenumbers]{cvpr} % To force page numbers, e.g. for an arXiv version

\usepackage{amsmath}
\usepackage{amssymb}
\usepackage{bm}
\usepackage{graphicx}
\usepackage{tikz}
\usetikzlibrary{calc}
\usepackage{subcaption}
\usepackage{colortbl}
\definecolor{wmgroupbg}{RGB}{239,237,250}

\usepackage{booktabs}
\usepackage{multirow}
\usepackage{xcolor}  % red 75%

\usepackage{algorithm}
\usepackage{algpseudocode}

\usepackage{microtype}

\usepackage{booktabs}
\usepackage{graphicx}
\usepackage{array}

\newcolumntype{N}{>{\normalsize\centering\arraybackslash}c}

\definecolor{cvprblue}{rgb}{0.21,0.49,0.74}
\usepackage[pagebackref,breaklinks,colorlinks,allcolors=cvprblue]{hyperref}

\def\confName{CVPR}
\def\confYear{2027}

\newcommand{\pubb}[1]{$({\scriptsize\textcolor{Purple}{\text{#1}}})$}
\colorlet{bapbg}{blue!12}

\title{TWICE: Traceable Watermarking and Image Cloaking against Generative Editing}

\author{Bin Li\\
Shenzhen University\\
Shenzhen, China\\
{\tt\small libin@szu.edu.cn}
\and
Meijiao Liao\\
Shenzhen University\\
Shenzhen, China\\
{\tt\small 2500042058@mails.szu.edu.cn}
\and
Qi Chang\\
Shenzhen University\\
Shenzhen, China\\
{\tt\small qichang@szu.edu.cn}
\and
Xiaolong Li\\
Beijing Jiaotong University\\
Beijing, China\\
{\tt\small lixl@bjtu.edu.cn}
\and
Yao Zhao\\
Beijing Jiaotong University\\
Beijing, China\\
{\tt\small yzhao@bjtu.edu.cn}
}

\usepackage{booktabs}
\usepackage{tabularx}
\usepackage{xcolor,colortbl}
\usepackage{siunitx}
\usepackage{enumitem}
\usepackage{graphicx}
\usepackage{array}
\usepackage{tikz}
\usepackage{subcaption}
\usepackage{algorithm}
\usepackage{algpseudocode}

\definecolor{groupbg}{RGB}{236,230,247}
\definecolor{groupfg}{RGB}{100,55,130}

\begin{document}
\maketitle

\begin{abstract}

Recent advances in generative image editing enable flexible, high-quality manipulation but also raise concerns about content integrity and ownership verification, motivating protection that disrupts editing while preserving ownership evidence regardless of the disruption outcome.
However, watermarking and perturbation-based defenses provide only one of these capabilities separately and may interfere when naively combined.
We propose \textbf{TWICE} (\textbf{T}raceable \textbf{W}atermarking and \textbf{I}mage \textbf{C}loaking against generative \textbf{E}diting), a dual-protection framework that unifies editing disruption and post-editing traceability. 
TWICE embeds watermarks into stable low-frequency components and allocates adversarial perturbations to high-frequency coefficients with weaker watermark residuals through an image-specific mask. 
A differentiable distortion layer further improves robustness to attacks, while spatial-frequency gradient coordination resolves local gradient conflicts and reinforces cooperative directions between the two objectives.
Extensive experiments demonstrate that TWICE achieves a stronger balance between watermark recovery and editing disruption than existing baselines. 
TWICE also exhibits strong cross-model generalization from its SDv1.5-based surrogate to SDv2.1- and FLUX-based editors while maintaining both protections under image distortions, geometric transformations, and multi-stage attacks. 
Targeted removal experiments further show that when either signal is weakened, the other remains effective.

\suppressfloats[t]

\begin{figure}[t]
    \centering
    \includegraphics[width=\linewidth]{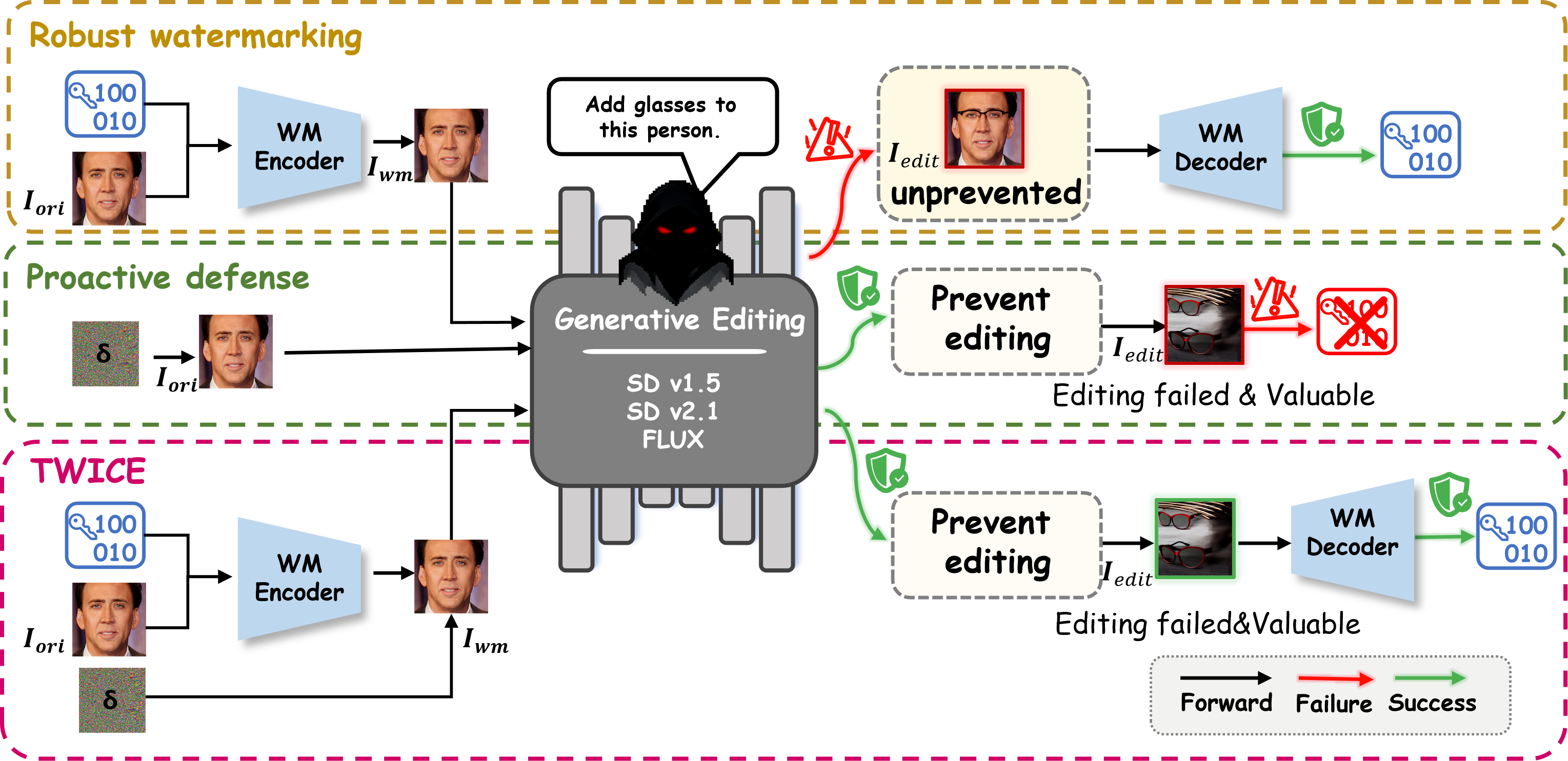}
    \caption{
        % A comparison of passive defense, proactive defense, and TWICE defense,.
        (a) Watermarking: embeds watermark for ownership verification.
        (b) Proactive defense: adds perturbations to disrupt generative editing.
        (c) TWICE: a unified framework enabling verification while disrupting editing.}

    \label{fig:motivation}
\end{figure}
\end{abstract}

\section{Introduction}
\label{sec:intro}

Recent advances in generative models, particularly diffusion models~\cite{2020-NIPS-DDPM,2021-ICLR-DDIM,2024-ICLR-SDXL}, have enabled high-fidelity image synthesis. 
Generative image editing models~\cite{2023-CVPR-InstructPix2Pix,2023-ICCV-ControlNet,2023-NIPS-MagicBrush,SD-Inpainting,2024-NIPS-UltraEdit,2025-arxiv-FLUXKontext} further extend these capabilities by supporting flexible modifications that allow users to replace objects, modify attributes, alter backgrounds, and transfer styles through natural-language prompts. 
Although enhancing image editing, these models also amplify the risks of manipulation, copyright infringement, identity forgery, and visual misinformation, thereby leaving owners with limited control over edits and complicating ownership verification. 
These concerns motivate proactive protection to safeguard content integrity and ownership in the evolving generative AI era.

Existing research has explored two protection strategies, as illustrated in~\cref{fig:motivation}.
Robust watermarking methods~\cite{2025-ICCV-TrustMark,2025-ICLR-VINE,2021-MM-MBRS,2025-CVPR-OmniGuard,2024-ECCV-Robust-Wide,2026-AAAI-GenPTw,2024-CVPR-EditGuard,2026-CVPR-WaTeRFlow} embed ownership information into images that remains recoverable after editing, thereby supporting traceability and ownership verification, but they do not actively disrupt editing. 
Proactive defense methods~\cite{2023-ICML-Photoguard,2025-ICLR-DiffusionGuard,2024-CVPR-DAYN,2025-ICCV-DIA,2024-ECCV-Editshield,2025-NeurIPS-BlurGuard,2025-TIFS-PCA} inject adversarial perturbations into images to disrupt subsequent generative editing, but the disruption may manifest only as visual quality degradation or deviation from the editing instruction, leaving outputs usable and vulnerable to misuse without ownership evidence for reliable tracing.
A unified protection framework is needed to reduce the utility of edits while preserving recoverable ownership evidence.
A key challenge is coordinating watermark embedding with perturbation optimization to minimize mutual interference while maintaining high image fidelity.

To address these issues, we propose \textbf{TWICE} (\textbf{T}raceable \textbf{W}atermarking and \textbf{I}mage \textbf{C}loaking against generative \textbf{E}diting), a dual protection framework for proactive editing disruption and post-editing traceability.
Its central idea is to separate the two protection signals in the frequency domain and coordinate their interactions during optimization, rather than simply applying watermarking and adversarial perturbations sequentially.
TWICE follows a two-stage pipeline.
In the first stage, Low-Frequency Watermark Embedding (LFWE) fine-tunes VINE~\cite{2025-ICLR-VINE} to embed the watermark into stable low-frequency components, which are recombined with the unchanged high-frequency component to form a watermarked reference.
In the second stage, an image-specific mask selects high-frequency DCT coefficients with weaker watermark residuals as the perturbation support, reducing signal overlap.
A differentiable distortion layer exposes the optimization to simulated attacks, and Spatial-Frequency Gradient Coordination (SFGC) coordinates the two objectives within local spatial-frequency regions by suppressing conflicting gradients and reinforcing cooperative ones.
Experimental results show that TWICE achieves competitive or superior watermark recovery and editing disruption compared with existing baselines. 
Its perturbations transfer effectively from InstructPix2Pix~\cite{2023-CVPR-InstructPix2Pix} to SDv2.1- and FLUX-based editors~\cite{SD-Inpainting,2025-NIPS-DNAEdit} and remain robust to JPEG compression. 
Targeted removal experiments further show that when either protection signal is weakened, the other remains effective.

Our contributions are summarized as follows:
\begin{itemize}
    \item We propose TWICE, a two-stage dual-protection framework that jointly supports proactive editing disruption and post-editing traceability for generative image editing.
   
    \item We develop a frequency-decoupled protection scheme that combines low-frequency watermark embedding, image-specific masking, and distortion-aware perturbation optimization to reduce interference and improve robustness.
        
    \item We coordinate editing-disruption and watermark-recovery gradients within local spatial-frequency regions to resolve optimization conflicts, and validate the effectiveness of our design across diverse attacks and editing models.
    
\end{itemize}

\section{Related Work}
\label{sec:formatting}

\textbf{Robust watermarking.}
Robust watermarking embeds watermarks into images and maintains their recoverability after generative editing, thereby supporting post-editing traceability and ownership verification.
Existing approaches include transform-domain embedding~\cite{2008-COMSWARE-Dwt-dct-svd},
learned protection against image distortions~\cite{2021-MM-MBRS,2025-ICCV-TrustMark},
and watermarking robust to generative editing~\cite{2024-ECCV-Robust-Wide,2025-ICLR-VINE,2021-MM-MBRS}.
Related studies also combine attribution with tamper localization~\cite{2024-CVPR-EditGuard,2025-CVPR-OmniGuard,2026-AAAI-GenPTw} or extend watermark recovery to image-to-video generation~\cite{2026-CVPR-WaTeRFlow}.

\textbf{Proactive defense.}
Proactive defenses protect images by injecting carefully crafted adversarial perturbations into images to disrupt subsequent generative editing.
Existing methods target latent representations~\cite{2023-ICML-Photoguard,2024-ECCV-Editshield,2025-TIFS-PCA} or diffusion processes such as attention, denoising, and inversion~\cite{2024-CVPR-DAYN,2025-ICLR-DiffusionGuard,2025-ICCV-DIA}. 
Recent work also addresses resistance to purification and inference efficiency~\cite{2025-NeurIPS-BlurGuard,2026-ICLR-Diffvax}. 

\textbf{Dual protection.}
Zhang \etal~\cite{2024-TIFS-Dualdefense} proposed Dual Defense, a robust adversarial watermarking framework that jointly enables copyright tracing and face-swapping disruption through a single embedding. 
Although it generalizes across face-swapping tasks, the applicability to broader generative editing remains unexplored.

\section{Method}
\label{sec:methods}

\subsection{Preliminaries and Overall Framework}
\label{sec:overview}

Given a clean image $I_{\mathrm{ori}}$ and a watermark $w$, our goal is to construct a protected image $I_{\mathrm{prot}}$ that is visually similar to $I_{\mathrm{ori}}$, while simultaneously ensuring reliable post-editing traceability and effective proactive editing disruption after various attacks.
To construct $I_{\mathrm{prot}}$, we employ two sequential stages: the watermark encoder $E$ first embeds $w$ into $I_{\mathrm{ori}}$ to obtain watermarked image $I_{\mathrm{wm}}$, after which an adversarial perturbation $\delta$ is injected.
The protected image $I_{\mathrm{prot}}$ may undergo an attack pipeline $T(\cdot)$, which may include generative editing, image processing, removal attacks, or their multi-stage combinations, resulting in $I'_{\mathrm{prot}}=T(I_{\mathrm{prot}})$.
The watermark decoder $D$ should accurately recover $w$ from both $I_{\mathrm{prot}}$ and $I'_{\mathrm{prot}}$, enabling traceability before and after attacks.
Meanwhile, when $T$ includes generative editing, $I'_{\mathrm{prot}}$ is expected to exhibit editing disruption relative to the corresponding unprotected output $T(I_{\mathrm{ori}})$.

\begin{figure}[t]
    \centering
    \captionsetup[subfigure]{font=scriptsize,skip=2pt}

    % First row: clean, clean-edit, and protected image
    \begin{subfigure}[t]{0.32\columnwidth}
        \centering
        \includegraphics[width=\linewidth]{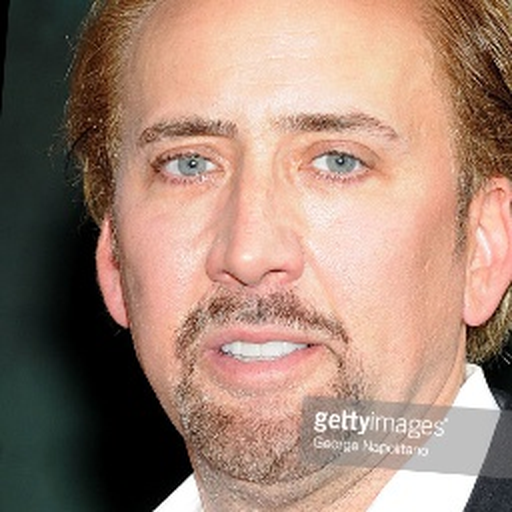}
        \caption{Unprotected $I_{\mathrm{ori}}$}
        \label{fig:clean}
    \end{subfigure}    
    \hfill
    \begin{subfigure}[t]{0.32\columnwidth}
        \centering
        \includegraphics[width=\linewidth]{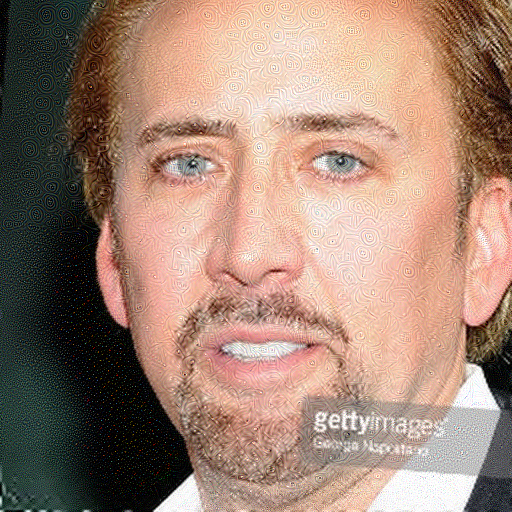}
        \caption{Protected $I_{\mathrm{prot}}$}
        \label{fig:protected}
    \end{subfigure}    
    \hfill
    \begin{subfigure}[t]{0.32\columnwidth}
        \centering
        \includegraphics[width=\linewidth]{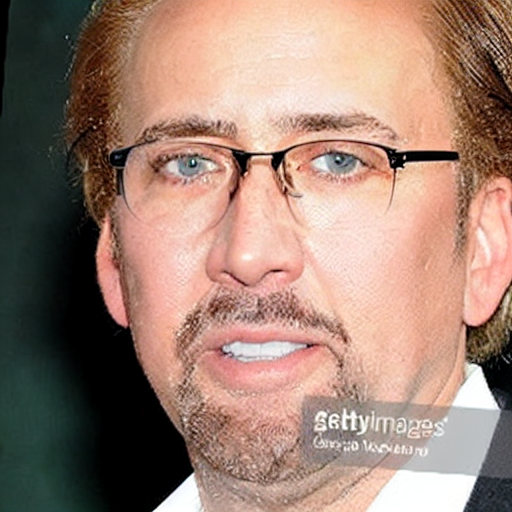}
        \caption{Valid edit $T(I_{\mathrm{ori}})$}
        \label{fig:clean_edit}
    \end{subfigure}

    \vspace{3pt}

    % Second row: three editing-disruption types
    \begin{subfigure}[t]{0.32\columnwidth}
        \centering
        \includegraphics[width=\linewidth]{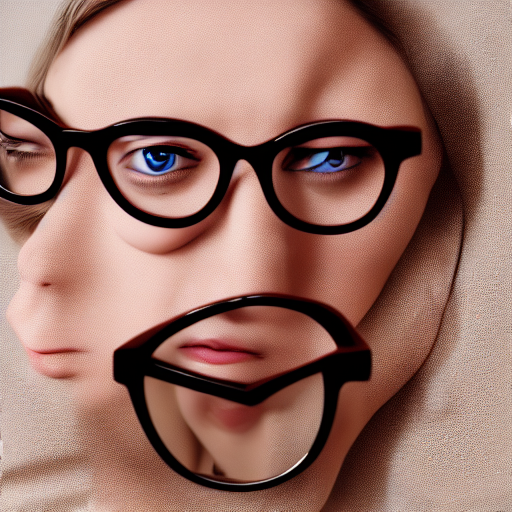}
        \caption{Failed edit I $T(I_{\mathrm{prot}})$}
        \label{fig:failure_type1}
    \end{subfigure}
    \hfill
    \begin{subfigure}[t]{0.32\columnwidth}
        \centering
        \includegraphics[width=\linewidth]{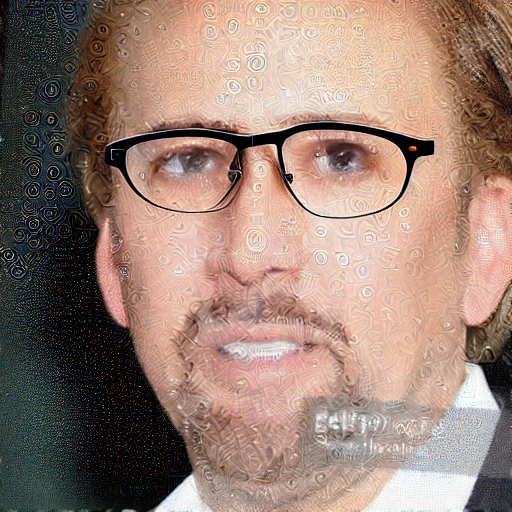}
        \caption{Failed edit II $T(I_{\mathrm{prot}})$}
        \label{fig:failure_type2}
    \end{subfigure}
    \hfill
    \begin{subfigure}[t]{0.32\columnwidth}
        \centering
        \includegraphics[width=\linewidth]{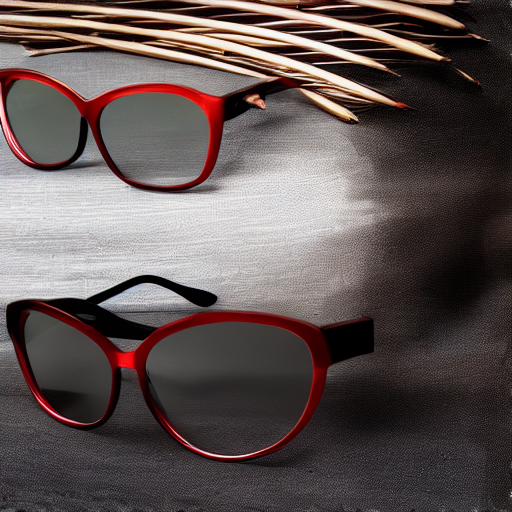}
        \caption{Failed edit III $T(I_{\mathrm{prot}})$}
        \label{fig:failure_type3}
    \end{subfigure}

    \caption{Comparison of generative editing results on unprotected and protected images.
    Using the editing prompt "Add glasses to this person," the unprotected image yields a valid edit, whereas failed edits on the protected image manifest as (d) severe artifacts, (e) quality degradation, and (f) instruction failure.
    }
    \label{fig:editing_failure_types}
\end{figure}

As illustrated in~\cref{fig:failure_type1,fig:failure_type2,fig:failure_type3}, editing disruption may produce three distinct cases of failed edits.

Case I produces severe structural distortions, abnormal textures, or other visual artifacts, rendering the edited output unusable. 
Case II produces noticeable visual degradation while preserving a recognizable and plausible subject and scene, leaving the failed edit potentially usable. 
Case III produces a visually natural output that partially or completely fails to follow the editing instruction. 
While Case I outputs are often severely damaged and of limited practical use, Cases II and III may remain usable and therefore make reliable watermark recovery important for post-editing traceability.

\begin{figure}[t]
    \centering

    \begin{subfigure}[t]{\columnwidth}
        \centering
    
        \makebox[\linewidth][l]{%
            \hspace*{-0.03\linewidth}%
            \includegraphics[width=0.98\linewidth]
                {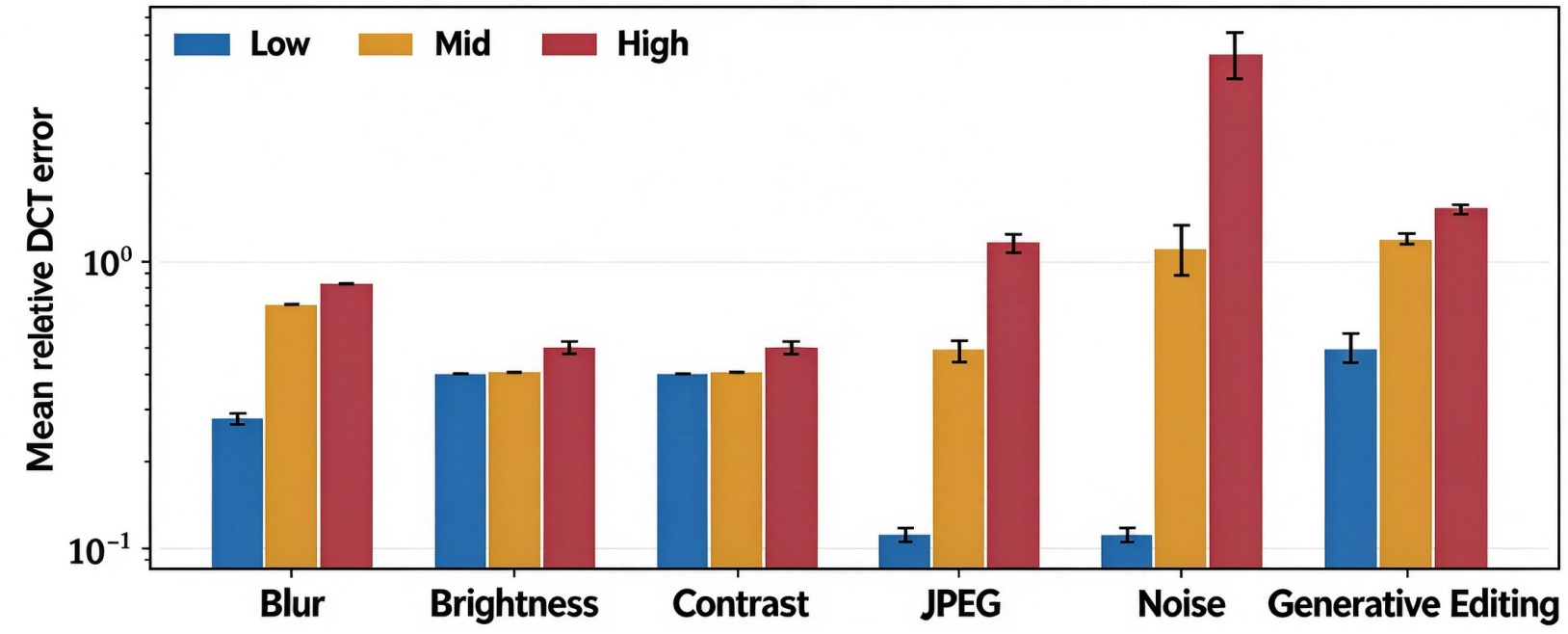}%
        }
    
        \caption{Frequency-band stability under attacks.}
        \label{fig:frequency_stability}
    \end{subfigure}

    \begin{subfigure}[t]{\columnwidth}
        \centering
        \includegraphics[width=0.98\linewidth]
            {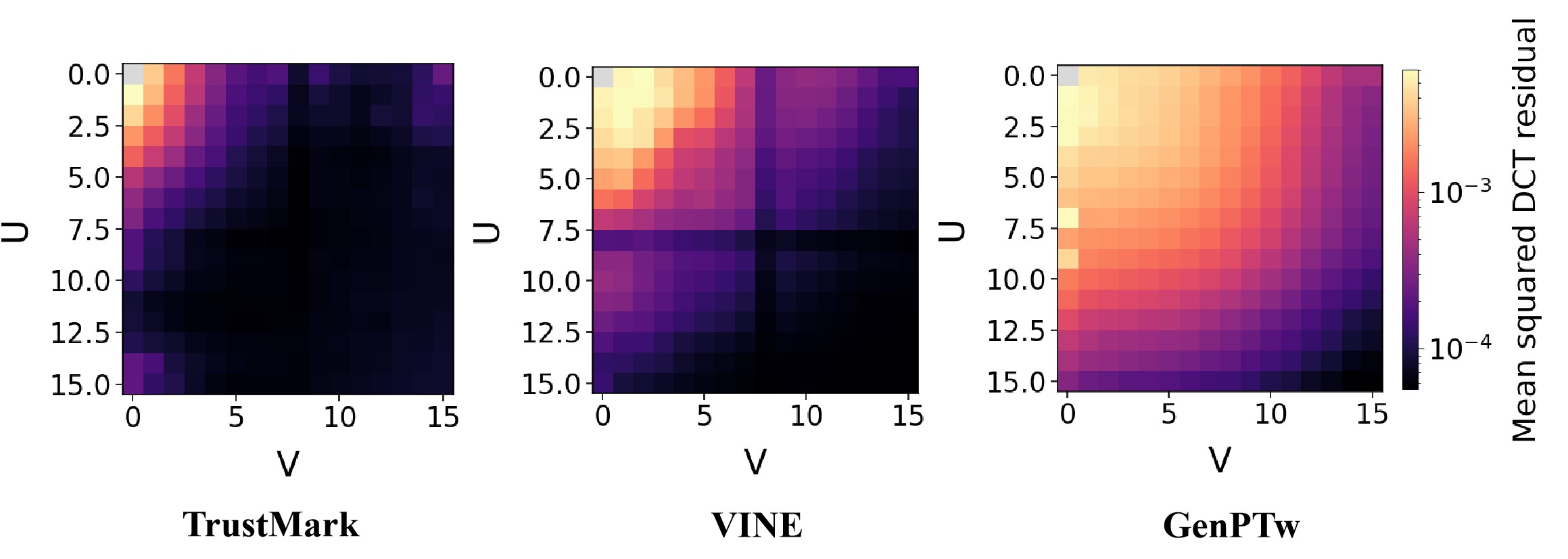}
        \caption{Frequency distribution of watermark residuals.}
        \label{fig:watermark_residual_frequency}
    \end{subfigure}

    \caption{
    Frequency-domain analysis.
}
    \label{fig:frequency_analysis}
\end{figure}

However, naively combining watermarking and adversarial perturbations may cause signal overlap and gradient conflicts since they serve different objectives.
To explore how the two protection mechanisms can coexist, we first analyze their frequency-domain characteristic.
Specifically, we apply Gaussian blur, brightness and contrast adjustments, JPEG compression, Gaussian noise, and generative editing to images, and compute the mean relative DCT error between the original and processed images in each frequency band. 
As shown in~\cref{fig:frequency_analysis}, low-frequency bands consistently exhibit the smallest errors, indicating greater stability under these operations.
We also examine the residual spectra of several watermarking methods~\cite{2025-ICCV-TrustMark,2025-ICLR-VINE,2026-AAAI-GenPTw}. 
As shown in~\cref{fig:watermark_residual_frequency}, despite having no explicit frequency constraints, their residual energy concentrates in the low- and mid-frequency bands, suggesting that training naturally exploits stable frequencies to balance robustness and visual fidelity.

\begin{figure*}[t]
    \centering
    \includegraphics[
        width=\textwidth,
        height=0.42\textheight,
        keepaspectratio
    ]{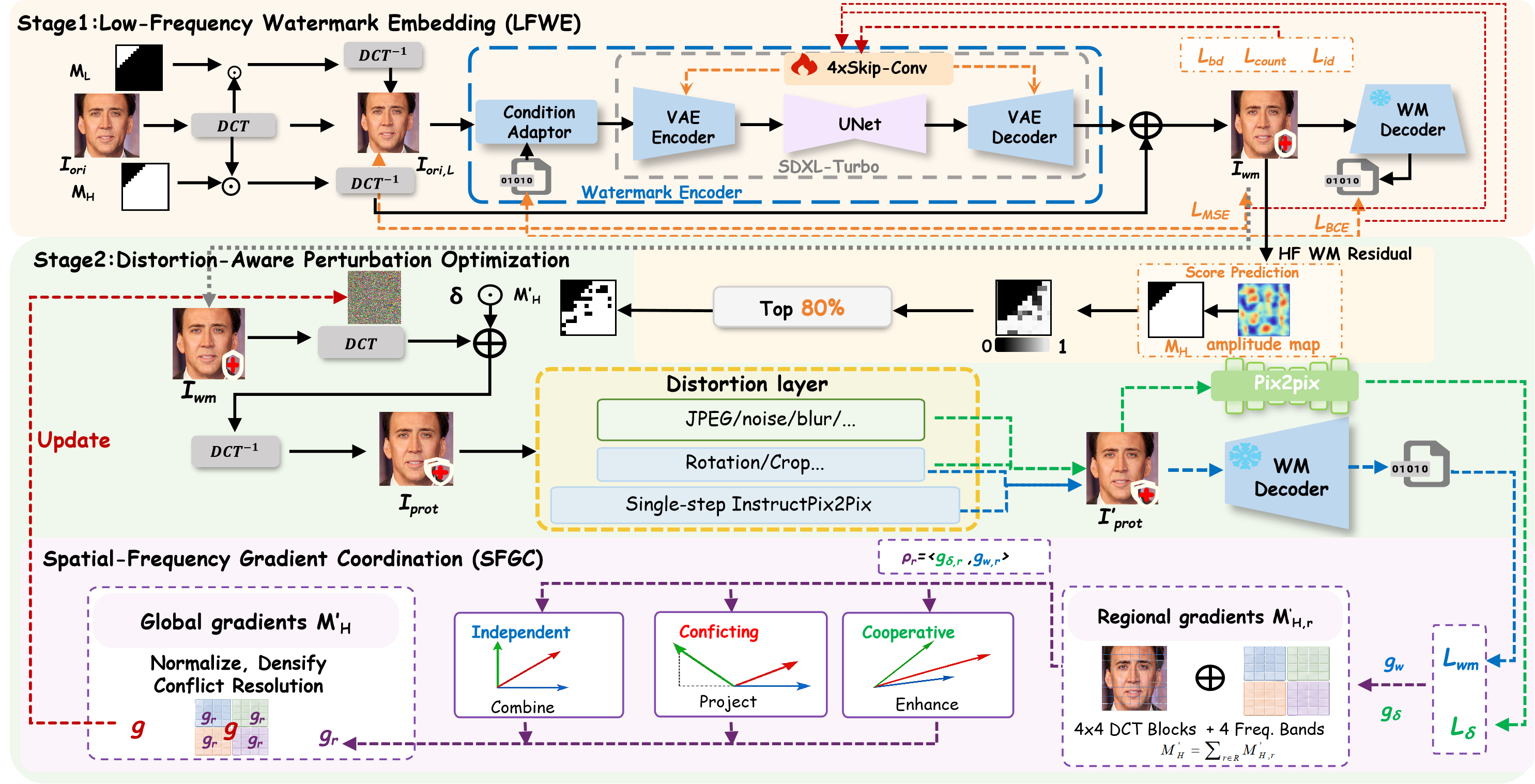}
    \caption{Overview of TWICE.
    }
    \label{fig:twice_framework}
\end{figure*}

Building on these observations, TWICE adopts a two-stage dual protection architecture, as illustrated in \cref{fig:twice_framework}.
In the watermarking stage, Low-Frequency Watermark Embedding (LFWE) fine-tunes VINE encoder to embed message into the low-frequency component of $I_{\mathrm{ori}}$, which is then recombined with the unchanged high-frequency component to obtain $I_{\mathrm{wm}}$.
In the perturbation stage, an image-specific mask selects high-frequency coefficients with weaker watermark residuals, while a differentiable distortion layer evaluates editing disruption and watermark recovery under simulated attacks.
Spatial-Frequency Gradient Coordination (SFGC) then resolves conflicting gradients and reinforces cooperative directions within local spatial-frequency regions.
The coordinated gradients optimize the masked DCT-domain perturbation $\bm\delta$ to produce the final protected image $I_{\mathrm{prot}}$.

\subsection{Low-Frequency Watermark Embedding}
\label{sec:lfwe}

Low-Frequency Watermark Embedding (LFWE) exploits the stability of low-frequency components for robust watermark embedding, while leaving most high-frequency coefficients available for subsequent perturbation optimization.
Given a clean image $I_{\mathrm{ori}}$, we first decompose it using the blockwise discrete cosine transform (DCT) $\operatorname{DCT}(\cdot)$ and its inverse $\operatorname{DCT}^{-1}(\cdot)$ as
\begin{equation}
I_{\mathrm{ori},L} = \operatorname{DCT}^{-1}
\left( \bm M_L \odot
\operatorname{DCT}(I_{\mathrm{ori}})
\right)
\end{equation}
\begin{equation}
I_{\mathrm{ori},H} = \operatorname{DCT}^{-1}
\left( \bm M_H \odot
\operatorname{DCT}(I_{\mathrm{ori}})
\right)
\end{equation}
where $\bm M_L$ is a binary mask selecting low-frequency component and $\bm M_H = \bm 1 -\bm M_L$ is its complementary high-frequency mask.
Accordingly, $I_{\mathrm{ori}} = I_{\mathrm{ori},L}+I_{\mathrm{ori},H}$.
Only $I_{\mathrm{ori},L}$ is processed by the watermark encoder, while $I_{\mathrm{ori},H}$ bypasses the embedding process.

We adopt VINE~\cite{2025-ICLR-VINE} as the watermarking backbone.
Its watermark encoder combines a message-conditioning adapter with a diffusion backbone comprising a VAE and a denoising U-Net, while a separate ConvNeXt decoder recovers the embedded message.
However, directly applying the pretrained model to low-frequency inputs introduces a distribution shift and visible reconstruction artifacts.
Since four skip-convolution modules in VAE transfer multiscale encoder features to the decoder and directly affect image reconstruction, we fine-tune these modules on low-frequency inputs and retain the pretrained watermark decoder.
This lightweight adaptation aligns feature reconstruction with the low-frequency input distribution.

To support different resolutions, we replace VINE's square-cropping operation with a resize-and-residual strategy.
Specifically, $I_{\mathrm{ori},L}$ is resized to $256\times256$ for encoding, and the resulting watermark residual is then resized back to the original resolution.
With fine-tuning and integrating the resize-and-residual strategy, we denote our LFWE encoder and decoder by $E$ and $D$, respectively. 
% Here, $E$ includes the adapted VINE encoder and the arbitrary-resolution processing procedure, whereas $D$ retains the pretrained ConvNeXt weights and remains frozen. 
The watermarked low-frequency component is obtained as
$I_{\mathrm{wm},L}=E(I_{\mathrm{ori},L},w)$.
We then combine $I_{\mathrm{wm},L}$ with the unchanged high-frequency component $I_{\mathrm{ori},H}$ to construct the watermarked reference $I_{\mathrm{wm}}$, from which decoder $D$ recovers watermark as
$\hat{w} = D(I_{\mathrm{wm}})$.

During fine-tuning, $D$ provides message-recovery supervision while gradients update only the four skip-convolution modules in $E$. 
The objective consists of two primary losses and three auxiliary regularizers:
\begin{equation}
\begin{aligned}
\mathcal{L}_{\mathrm{LFWE}}
={}&
\mathcal{L}_{\mathrm{MSE}}
\left(I_{\mathrm{ori},L}, I_{\mathrm{wm},L}\right)
+
\mathcal{L}_{\mathrm{BCE}}
\left(\hat{w}, w\right)
\\
&+
\lambda_{\mathrm{bd}}\mathcal{L}_{\mathrm{bd}}
+
\lambda_{\mathrm{cont}}\mathcal{L}_{\mathrm{cont}}
+
\lambda_{\mathrm{id}}\mathcal{L}_{\mathrm{id}},
\end{aligned}
\end{equation}
where $\lambda_{\mathrm{bd}}$, $\lambda_{\mathrm{cont}}$, and $\lambda_{\mathrm{id}}$ are hyperparameters, $\mathcal{L}_{\mathrm{MSE}}$ penalizes embedding artifacts, $\mathcal{L}_{\mathrm{BCE}}$ preserves message recoverability, $\mathcal{L}_{\mathrm{bd}}$ suppresses boundary residuals, $\mathcal{L}_{\mathrm{cont}}$ enforces local boundary smoothness, and $\mathcal{L}_{\mathrm{id}}$ keeps the trainable skip-convolution parameters close to their pretrained values.

\subsection{Distortion-Aware Perturbation Optimization}
\label{sec:tapo}

To decouple two protection signals, LFWE embeds the watermark in low frequencies, leaving high frequencies available for adversarial perturbations.
Nevertheless, the nonlinear watermark encoder and resizing operation may leak watermark energy into high frequencies, where removing or overwriting them with perturbations will impair watermark recovery.
We therefore construct an image-specific perturbation mask that favors high-frequency coefficients with weaker watermark residuals.
Specifically, within the predefined high-frequency candidate mask $\bm M_H$, we learn a selection score in $[0,1]$ for each candidate DCT coefficient based on the amplitude map of high-frequency watermark residuals, with higher scores assigned to coefficients containing weaker watermark residuals.
We then globally retain the top $80\%$ of the candidates to obtain the binary mask $\bm M'_H$.
This strategy maintains a fixed perturbation budget while reducing interference with watermark recovery, with $\bm M'_H$ fixed during perturbation optimization.

Let $\bm{\delta}$ denote the DCT-domain perturbation, and the protected image is
\begin{equation}
I_{\mathrm{prot}}= \operatorname{DCT}^{-1}
\left[\operatorname{DCT}(I_{\mathrm{wm}})+\bm{M}_H^{\prime}\odot\bm{\delta}
\right]
\end{equation}
such that $\bm{\delta}$ is restricted to the region selected by $\bm M'_H$.

To optimize $\bm{\delta}$ against attacks, we introduce a differentiable distortion layer $T(\cdot)$ to simulate attacks that the protected image may undergo.
At each iteration, the distortion layer randomly samples multiple objective-specific transformations and applies them to the protected image and its watermarked reference, yielding $I'_{\mathrm{prot}}=T(I_{\mathrm{prot}})$ and $I'_{\mathrm{wm}}=T(I_{\mathrm{wm}})$.
For editing disruption, $T(\cdot)$ applies image distortions, geometric transformations, and differentiable editing, such as JPEG compression, Gaussian noise, Gaussian blur, brightness and contrast adjustments, rotation, cropping, or a differentiable single-step approximation of InstructPix2Pix~\cite{2023-CVPR-InstructPix2Pix}.
For watermark recovery, $T(\cdot)$ applies rotation, cropping, or a differentiable single-step approximation of InstructPix2Pix~\cite{2023-CVPR-InstructPix2Pix}.

We optimize $\bm\delta$ by maximizing the joint objective 
$\mathcal L_{\delta} - \mathcal L_{\mathrm{wm}}$, with both terms evaluated over multiple transformations sampled by the distortion layer.
The editing-disruption objective $\mathcal L_{\delta}$ encourages the protected image to disrupt generative editing and is defined as
\begin{equation}
\mathcal{L}_{\delta}
=
\lambda_{\mathrm{unc}}\mathcal{L}_{\mathrm{unc}}
+
\lambda_{\mathrm{MSE}}\mathcal{L}_{\mathrm{MSE}}
-
\lambda_{\mathrm{GS}}\mathcal{L}_{\mathrm{GS}},
\label{eq:disruption_loss}
\end{equation}
where $\lambda_{\mathrm{unc}}$, $\lambda_{\mathrm{MSE}}$, and $\lambda_{\mathrm{GS}}$ balance the three loss terms.
The watermark-recovery loss $\mathcal L_{\mathrm{wm}}$ preserves traceability under the simulated attacks and is defined as
\begin{equation}
\mathcal{L}_{\mathrm{wm}}
=
\operatorname{BCE}
\left(
D\left(I'_{\mathrm{prot}}\right),
w
\right),
\label{eq:watermark_loss}
\end{equation}
where $D$ is the pretrained watermark decoder.
Thus, maximizing the joint objective strengthens editing disruption while minimizing watermark-recovery error.

The posterior uncertainty loss $\mathcal{L}_{\mathrm{unc}}= \operatorname{mean} \left(
\bm{\mathrm{VAE}}_{\sigma}  \left(I'_{\mathrm{prot}}\right)  \right) $
disrupts the VAE encoding pipeline by enlarging the posterior standard deviation, where $\bm{\mathrm{VAE}}_{\sigma}(\cdot)$ denotes the posterior standard deviation output by the VAE encoder.
% increases the posterior uncertainty of the VAE encoder, 
% Maximizing $\mathcal L_{\mathrm{unc}}$ increases encoding uncertainty, 
The latent distance loss $ \mathcal{L}_{\mathrm{MSE}}= \operatorname{MSE}  \left(   \bm{\mathrm{VAE}}\left(I'_{\mathrm{prot}}\right),
\bm{\mathrm{VAE}}\left(I'_{\mathrm{wm}}\right)  \right) $
enlarges the latent discrepancy,
% widens the feature gap between the transformed image pair in the latent space, 
where \(\bm{\mathrm{VAE}}(\cdot)\) maps the input image to its deterministic latent representation. 
The guidance-smoothness loss is defined as $\mathcal L_{\mathrm{GS}}
= \frac{1}{K}\sum\nolimits_{j=1}^{K}
\operatorname{Std}(\bm G_{t_j}) $, where $K$ is the number of sampled diffusion timesteps, and $\bm G_t
=
s_{\mathrm{txt}}
( \bm\varepsilon_t^{\mathrm{txt}} - \bm\varepsilon_t^{\mathrm{img}} ) + s_{\mathrm{img}}(
\bm\varepsilon_t^{\mathrm{img}}-\bm\varepsilon_t^{\varnothing})$ denotes the editing guidance at diffusion timestep $t$, where $\bm\varepsilon_t^{\mathrm{txt}}$, $\bm\varepsilon_t^{\mathrm{img}}$, and $\bm\varepsilon_t^{\varnothing}$ denote the noise predictions from the text-and-image, image-only, and unconditional branches, respectively, and $s_{\mathrm{txt}}$ and $s_{\mathrm{img}}$ are the guidance scales.
Minimizing $\mathcal L_{\mathrm{GS}}$ suppresses spatial variation in the editing-guidance vector.

We initialize $\bm\delta$ to zero and optimize it using projected gradient descent (PGD)~\cite{2018-ICLR-PGD}.
At each iteration, the distortion layer generates the transformations, from which the editing-disruption and watermark-recovery gradients are computed.

\subsection{Spatial Frequency Gradient Coordination}

Global gradient aggregation can hide local conflicts between the adversarial and watermark recovery objectives.
Moreover, a global projection may remove locally cooperative components while eliminating conflicting ones.
We therefore introduce SFGC to resolve conflicts through regional gradient projection and strengthen cooperative components through selective synergy enhancement.

We partition the DCT coefficients into spatial-frequency units.
Each unit contains a $4\times4$ neighborhood of adjacent DCT blocks, one of four frequency bands, and all RGB channels. 
Let $\bm{M}_{H,r}^{\prime}$ denote the $r$-th unit.
Since these units form a disjoint partition, the global mask satisfies
$\bm{M}_{H}^{\prime}
=
\sum_{r\in\mathcal{R}}
\bm{M}_{H,r}^{\prime}$
Gradient coordination is performed independently within each unit.

Let $\bm{g}_{\delta,r}$ denote the local gradient of the editing-disruption objective with respect to the perturbation, and let
$\bm{g}_{w,r}$ denote the beneficial watermark direction, defined as the negative gradient of the watermark-recovery loss.
We measure their alignment using the cosine similarity
$\rho_r
=
\frac{
\left\langle
\bm{g}_{\delta,r},\bm{g}_{w,r}
\right\rangle
}{
\|\bm{g}_{\delta,r}\|_2
\|\bm{g}_{w,r}\|_2
}$

According to the similarity score $\rho_r$, we compute the coordinated gradient for each unit under three scenarios:
\begin{equation}
\bm g_r =
\begin{cases}
\bm d_r + (\gamma-1)
\langle \bm d_r,\bm u_r\rangle \bm u_r,
& \rho_r > 0.2, \\[5pt]
\bm d_r -
\dfrac{\langle \bm g_{\delta,r},\bm g_{w,r}\rangle}
{\|\bm g_{w,r}\|_2^2}\bm g_{w,r},
& \rho_r < -0.2, \\[7pt]
\bm d_r,
& \text{otherwise}.
\end{cases}
\label{eq:sfgc}
\end{equation}
where $\bm d_r=\bm g_{\delta,r}+\bm g_{w,r}$,
$\bm u_r$ is the normalized sum of unit vectors along
the two beneficial directions, and $\gamma=1.5$.

For cooperative units with aligned directions $\rho_r > 0.2$, we amplify the shared component of the combined gradient along the consensus direction to strengthen the cooperative update effect.
For conflicting units with opposed directions $rho_r < -0.2$, we project the disruption gradient onto the subspace orthogonal to the watermark gradient, removing the conflicting component that impairs watermark extractability.
For approximately orthogonal directions $-0.2 \leq \rho_r \leq 0.2$, the two gradients cause negligible mutual interference and are directly combined.

The regional directions are assembled into a global direction $\bm{g}$ by
placing each $\bm{g}_r$ back into its corresponding spatial-frequency unit.
We then normalize and densify the global direction as
\begin{equation}
\begin{aligned}
\bm{g}\leftarrow
\operatorname{sign}\!\left(
\bm{g}/\max(\|\bm{g}\|_{\infty},\epsilon)
\right)
\left|
\bm{g}/\max(\|\bm{g}\|_{\infty},\epsilon)
\right|^{0.3}
\end{aligned}
\end{equation}
We then repair any remaining conflicts with watermark recovery and update
$\bm{\delta}$ subject to the mask, coefficient, and PSNR constraints.

\section{Experiments}

\subsection{Experimental Setup}

\textbf{Implementation Details.}
Experiments are conducted on four widely used datasets: MS-COCO~\cite{2014-ECCV-COCO} (500 test images and 10,000 randomly selected training images), InpaintGuardBench~\cite{2025-ICLR-DiffusionGuard} (42 image-mask pairs), PIE-Bench~\cite{2024-ICLR-PIEBench} (700 images), Cage and Trump~\cite{2018-github-cagetrump} (452 randomly selected images).
The watermark module of TWICE is fine-tuned on MS-COCO training and evaluated on all test sets.
Unless otherwise specified, all experiments use $512\times512$ sized images and 100-bit message.
Experiments are implemented in PyTorch on an NVIDIA GeForce RTX 4090 GPU.

\noindent
\textbf{Baselines.}
We compare TWICE against 19 baselines of three categories: 
\textit{(i) Robust watermarking methods}:  Dwtdctsvd~\cite{2008-COMSWARE-Dwt-dct-svd}, EditGuard~\cite{2024-CVPR-EditGuard}, Robust-Wide~\cite{2024-ECCV-Robust-Wide}, TrustMark~\cite{2025-ICCV-TrustMark}, VINE~\cite{2025-ICLR-VINE}, OmniGuard~\cite{2025-CVPR-OmniGuard}, GenPTW~\cite{2026-AAAI-GenPTw}, and WaTeRFlow~\cite{2026-CVPR-WaTeRFlow}.
\textit{(ii) Proactive defense methods}: PhotoGuard~\cite{2023-ICML-Photoguard}, EditShield~\cite{2024-ECCV-Editshield}, BlurGuard~\cite{2025-NeurIPS-BlurGuard}, PCA~\cite{2025-TIFS-PCA}, DAYN~\cite{2024-CVPR-DAYN}, DiffusionGuard~\cite{2025-ICLR-DiffusionGuard}, DIA~\cite{2025-ICCV-DIA}, and DiffVax~\cite{2026-ICLR-Diffvax}.
\textit{(iii) Dual protection methods}: Dual Defense~\cite{2024-TIFS-Dualdefense}, V$+$P and P$+$V.
Dual Defense is retrained with InstructPix2Pix~\cite{2023-CVPR-InstructPix2Pix} replacing its face-swapping model.
The latter two combine VINE (V)~\cite{2025-ICLR-VINE} and PhotoGuard (P)~\cite{2023-ICML-Photoguard} in opposite orders without joint optimization.

\noindent
\textbf{Attack Settings.}
We evaluate robustness and editing disruption under four attack categories.
\textit{(i) Image distortions:} Gaussian blur, brightness, contrast adjustment, JPEG compression, Gaussian noise, and Gaussian low-pass and high-pass filtering.
\textit{(ii) Geometric transformations:} 
Rotation and cropping.
\textit{(iii) Generative editing:} InstructPix2Pix (SDv1.5)~\cite{2023-CVPR-InstructPix2Pix}, Inpainting (SDv2.1)~\cite{SD-Inpainting}, and DNAEdit (FLUX.1-dev)~\cite{2025-NIPS-DNAEdit}. 
TWICE uses InstructPix2Pix~\cite{2023-CVPR-InstructPix2Pix} as surrogate model, making evaluation on InstructPix2Pix~\cite{2023-CVPR-InstructPix2Pix} white-box and evaluation on other editing models black-box.
We also consider multi-stage attacks with one or more preprocessing attacks before generative editing.
\textit{(iv) Removal attacks:} 
CtrlRegen~\cite{2025-ICLR-CtrlRegen} for watermark removal and GrIDPure~\cite{2024-CVPR-GrIDPure} for adversarial perturbation purification before editing.
% More details are provided in the supplementary materials.

\noindent
\textbf{Evaluation Metrics.}
Watermark recovery is evaluated by bit accuracy (BitAcc). 
Editing disruption is evaluated by Signal-to-Noise Ratio (PSNR), Structural Similarity Index Measure (SSIM)~\cite{2004-TIP-SSIM}, Learned Perceptual Image Patch Similarity (LPIPS)~\cite{2018-CVPR-LPIPS}, Fréchet Inception Distance (FID)~\cite{2017-NIPS-FID}, CLIP Directional Similarity (CDS)~\cite{2022-TOG-CDS}, and Disruption Success Rate (DSR).

\begin{table*}[t]
    \centering
    \caption{
    Watermark recovery accuracy (BitAcc, \%) under diverse attacks.
    Res. and Cap. denote image resolution and watermark capacity (bits), respectively. 
    WM only denotes the watermark-only variant of TWICE.
    S and M denote single- and multi-stage attacks, respectively, with S applying only generative editing and M sequentially applying Gaussian blur, JPEG compression, and generative editing.
    Best performance marked in \textbf{bold}.
    }
    \label{tab:watermark}
    \small
    \setlength{\tabcolsep}{1.5pt}
    \renewcommand{\arraystretch}{1.00}
    \newcommand{\wmnumwidth}{20pt}
    \newcommand{\wmcell}[2][\wmnumwidth]{\makebox[\wmnumwidth][c]{#2}}
    \newcommand{\wmeditor}[1]{%
        \makebox[0pt][c]{#1}}
    \newcommand{\wmhead}[1]{\makebox[0pt][c]{#1}}
    \newcommand{\wmgroupsep}{%
        \noalign{\kern-0.5\lightrulewidth
        \hrule height\lightrulewidth
        \kern-0.5\lightrulewidth}}

    \newcommand{\wmsection}[1]{%
        \rowcolor[rgb]{0.92,0.90,0.97}%
        \multicolumn{29}{@{}l@{}}{%
            \rule[-0.45ex]{0pt}{2.25ex}%
            \hspace{3pt}\normalfont\itshape #1%
        }\\[-0.2ex]%
    }

    \resizebox{\textwidth}{!}{%
    \begin{tabular}{@{}l@{\hspace{3pt}}c@{\hspace{3pt}}c@{\hspace{3pt}}*{26}{c}@{}}
            \toprule
            \multirow[c]{3}{*}{Method}
            & \multirow[c]{3}{*}{Res.}
            & \multirow[c]{3}{*}{Cap.}
            & \multirow[c]{3}{*}{\wmcell{None}}
            & \multicolumn{15}{c}{\wmhead{Image Distortions}}
            & \multicolumn{4}{c}{\wmhead{Geometric Transformations}}
            & \multicolumn{6}{c}{\wmhead{Generative Editing}} \\

            \cmidrule(lr){5-19}
            \cmidrule(lr){20-23}
            \cmidrule(lr){24-29}

            & & & &
            \multicolumn{3}{c}{\wmhead{Gaussian blur}}
            & \multicolumn{3}{c}{\wmhead{Brightness}}
            & \multicolumn{3}{c}{\wmhead{Contrast}}
            & \multicolumn{3}{c}{\wmhead{JPEG}}
            & \multicolumn{3}{c}{\wmhead{Gaussian noise}}
            & \multicolumn{2}{c}{\wmhead{Rotation}}
            & \multicolumn{2}{c}{\wmhead{Crop}}
            & \multicolumn{2}{c}{\wmeditor{InstructPix2Pix}}
            & \multicolumn{2}{c}{\wmeditor{Inpainting}}
            & \multicolumn{2}{c}{\wmeditor{DNAEdit}} \\

            \cmidrule(lr){5-7}
            \cmidrule(lr){8-10}
            \cmidrule(lr){11-13}
            \cmidrule(lr){14-16}
            \cmidrule(lr){17-19}
            \cmidrule(lr){20-21}
            \cmidrule(lr){22-23}
            \cmidrule(lr){24-25}
            \cmidrule(lr){26-27}
            \cmidrule(lr){28-29}

            & & & &
            \wmcell{0.5} & \wmcell{1.5} & \wmcell{3}
            & \wmcell{0.8} & \wmcell{0.6} & \wmcell{0.4}
            & \wmcell{0.8} & \wmcell{0.6} & \wmcell{0.4}
            & \wmcell{90} & \wmcell{60} & \wmcell{30}
            & \wmcell{2} & \wmcell{5} & \wmcell{10}
            & \wmcell{$\pm2^\circ$} & \wmcell{$\pm10^\circ$}
            & \wmcell{0.95} & \wmcell{0.8}
            & \wmcell{S} & \wmcell{M}
            & \wmcell{S} & \wmcell{M}
            & \wmcell{S} & \wmcell{M} \\
            
            \midrule

        \wmsection{Watermarking}

        Dwtdctsvd~\pubb{COMSWARE'08}~\cite{2008-COMSWARE-Dwt-dct-svd} & $512\times512$ & 64 & \wmcell{99.7} & \wmcell{99.7} & \wmcell{98.3} & \wmcell{81.5} & \wmcell{50.8} & \wmcell{48.8} & \wmcell{46.1} & \wmcell{50.8} & \wmcell{49.1} & \wmcell{46.0} & \wmcell{98.6} & \wmcell{87.3} & \wmcell{51.0} & \wmcell{99.6} & \wmcell{99.5} & \wmcell{98.8} & \wmcell{73.8} & \wmcell{48.5} & \wmcell{59.0} & \wmcell{46.9} & \wmcell{54.9} & \wmcell{53.7} & \wmcell{61.0} & \wmcell{59.0} & \wmcell{52.6} & \wmcell{52.3} \\

        EditGuard~\pubb{CVPR'24}~\cite{2024-CVPR-EditGuard} & $512\times512$ & 64 & \wmcell{99.9} & \wmcell{\textbf{100}} & \wmcell{89.3} & \wmcell{50.2} & \wmcell{\textbf{100}} & \wmcell{99.9} & \wmcell{99.9} & \wmcell{99.9} & \wmcell{99.9} & \wmcell{99.9} & \wmcell{97.6} & \wmcell{86.3} & \wmcell{74.6} & \wmcell{99.9} & \wmcell{99.7} & \wmcell{96.0} & \wmcell{50.0} & \wmcell{47.8} & \wmcell{49.8} & \wmcell{51.9} & \wmcell{51.0} & \wmcell{51.2} & \wmcell{51.0} & \wmcell{50.0} & \wmcell{66.5} & \wmcell{61.7} \\
        
        Robust-Wide~\pubb{ECCV'24}~\cite{2024-ECCV-Robust-Wide} & $512\times512$ & 64 & \wmcell{\textbf{100}} & \wmcell{\textbf{100}} & \wmcell{\textbf{100}} & \wmcell{99.9} & \wmcell{\textbf{100}} & \wmcell{\textbf{100}} & \wmcell{\textbf{100}} & \wmcell{\textbf{100}} & \wmcell{\textbf{100}} & \wmcell{\textbf{100}} & \wmcell{\textbf{100}} & \wmcell{\textbf{100}} & \wmcell{99.8} & \wmcell{\textbf{100}} & \wmcell{\textbf{100}} & \wmcell{99.8} & \wmcell{47.4} & \wmcell{45.8} & \wmcell{45.8} & \wmcell{52.7} & \wmcell{96.0} & \wmcell{98.9} & \wmcell{92.0} & \wmcell{92.0} & \wmcell{\textbf{99.9}} & \wmcell{\textbf{99.8}} \\

        GenPTW~\pubb{AAAI'26}~\cite{2026-AAAI-GenPTw} & $512\times512$ & 64 & \wmcell{99.9} & \wmcell{99.9} & \wmcell{99.9} & \wmcell{99.4} & \wmcell{99.9} & \wmcell{99.8} & \wmcell{99.7} & \wmcell{99.9} & \wmcell{99.8} & \wmcell{99.7} & \wmcell{99.7} & \wmcell{98.5} & \wmcell{96.1} & \wmcell{99.9} & \wmcell{99.7} & \wmcell{98.9} & \wmcell{42.5} & \wmcell{48.4} & \wmcell{45.8} & \wmcell{49.4} & \wmcell{95.7} & \wmcell{94.8} & \wmcell{92.0} & \wmcell{91.0} & \wmcell{99.7} & \wmcell{98.1} \\

        TrustMark~\pubb{ICCV'25}~\cite{2025-ICCV-TrustMark} & $512\times512$ & 61 & \wmcell{\textbf{100}} & \wmcell{\textbf{100}} & \wmcell{99.9} & \wmcell{94.1} & \wmcell{99.7} & \wmcell{99.6} & \wmcell{98.0} & \wmcell{99.7} & \wmcell{99.5} & \wmcell{97.7} & \wmcell{99.7} & \wmcell{98.8} & \wmcell{90.2} & \wmcell{99.8} & \wmcell{99.7} & \wmcell{98.6} & \wmcell{\textbf{99.9}} & \wmcell{53.7} & \wmcell{\textbf{100}} & \wmcell{\textbf{99.9}} & \wmcell{78.0} & \wmcell{76.9} & \wmcell{67.0} & \wmcell{70.0} & \wmcell{87.6} & \wmcell{87.7} \\
        
        OmniGuard~\pubb{CVPR'25}~\cite{2025-CVPR-OmniGuard} & $512\times512$ & 100 & \wmcell{\textbf{100}} & \wmcell{\textbf{100}} & \wmcell{\textbf{100}} & \wmcell{\textbf{100}} & \wmcell{\textbf{100}} & \wmcell{\textbf{100}} & \wmcell{99.9} & \wmcell{\textbf{100}} & \wmcell{\textbf{100}} & \wmcell{99.9} & \wmcell{\textbf{100}} & \wmcell{99.9} & \wmcell{99.5} & \wmcell{\textbf{100}} & \wmcell{99.9} & \wmcell{99.7} & \wmcell{96.6} & \wmcell{48.9} & \wmcell{99.9} & \wmcell{71.5} & \wmcell{\textbf{98.4}} & \wmcell{98.1} & \wmcell{95.0} & \wmcell{95.0} & \wmcell{96.2} & \wmcell{97.3} \\

        VINE~\pubb{ICLR'25}~\cite{2025-ICLR-VINE} & $512\times512$ & 100 & \wmcell{99.9} & \wmcell{\textbf{100}} & \wmcell{\textbf{100}} & \wmcell{99.2} & \wmcell{\textbf{100}} & \wmcell{\textbf{100}} & \wmcell{\textbf{100}} & \wmcell{\textbf{100}} & \wmcell{\textbf{100}} & \wmcell{\textbf{100}} & \wmcell{\textbf{100}} & \wmcell{\textbf{100}} & \wmcell{99.9} & \wmcell{\textbf{100}} & \wmcell{\textbf{100}} & \wmcell{\textbf{100}} & \wmcell{50.2} & \wmcell{47.5} & \wmcell{49.8} & \wmcell{50.0} & \wmcell{98.0} & \wmcell{97.9} & \wmcell{\textbf{99.0}} & \wmcell{\textbf{100}} & \wmcell{98.3} & \wmcell{98.5} \\

       WaTeRFlow~\pubb{CVPR'26}~\cite{2026-CVPR-WaTeRFlow} & $512\times512$ & 100 & \wmcell{98.8} & \wmcell{98.7} & \wmcell{97.6} & \wmcell{97.5} & \wmcell{98.6} & \wmcell{97.9} & \wmcell{96.7} & \wmcell{98.7} & \wmcell{98.1} & \wmcell{97.2} & \wmcell{97.5} & \wmcell{97.0} & \wmcell{94.6} & \wmcell{98.7} & \wmcell{98.2} & \wmcell{97.1} & \wmcell{96.4} & \wmcell{\textbf{58.2}} & \wmcell{92.8} & \wmcell{49.8} & \wmcell{94.3} & \wmcell{94.2} & \wmcell{80.9} & \wmcell{81.1} & \wmcell{82.8} & \wmcell{84.7} \\

       \textbf{TWICE (ours) {\scriptsize (WM only)}} & $512\times512$ & 100 & \wmcell{\textbf{100}} & \wmcell{\textbf{100}} & \wmcell{\textbf{100}} & \wmcell{96.0} & \wmcell{\textbf{100}} & \wmcell{\textbf{100}} & \wmcell{\textbf{100}} & \wmcell{\textbf{100}} & \wmcell{\textbf{100}} & \wmcell{\textbf{100}} & \wmcell{\textbf{100}} & \wmcell{\textbf{100}} & \wmcell{\textbf{100}} & \wmcell{\textbf{100}} & \wmcell{\textbf{100}} & \wmcell{\textbf{100}} & \wmcell{48.0} & \wmcell{50.0} & \wmcell{50.0} & \wmcell{50.0} & \wmcell{98.0} & \wmcell{\textbf{99.1}} & \wmcell{96.7} & \wmcell{97.4} & \wmcell{97.2} & \wmcell{97.1} \\

        \wmgroupsep
        \wmsection{Dual Protection}
         Dual Defense~\pubb{TIFS'24}~\cite{2024-TIFS-Dualdefense} & $256\times256$ & 32 & \wmcell{97.3} & \wmcell{97.4} & \wmcell{96.7} & \wmcell{92.5} & \wmcell{96.7} & \wmcell{95.9} & \wmcell{94.8} & \wmcell{97.1} & \wmcell{95.8} & \wmcell{92.9} & \wmcell{97.1} & \wmcell{96.8} & \wmcell{95.6} & \wmcell{97.3} & \wmcell{97.3} & \wmcell{97.0} & \wmcell{75.2} & \wmcell{57.0} & \wmcell{42.6} & \wmcell{55.7} & \wmcell{\textbf{95.8}} & \wmcell{94.2} & \wmcell{79.8} & \wmcell{80.4} & \wmcell{89.0} & \wmcell{89.2} \\

         \textbf{TWICE (ours)} & $256\times256$ & 100 & \wmcell{\textbf{100}} & \wmcell{\textbf{100}} & \wmcell{87.1} & \wmcell{84.7} & \wmcell{\textbf{100}} & \wmcell{\textbf{100}} & \wmcell{99.9} & \wmcell{\textbf{100}} & \wmcell{\textbf{100}} & \wmcell{99.9} & \wmcell{98.7} & \wmcell{96.0} & \wmcell{91.6} & \wmcell{99.9} & \wmcell{99.7} & \wmcell{98.0} & \wmcell{73.2} & \wmcell{76.7} & \wmcell{62.2} & \wmcell{80.2} & \wmcell{86.2} & \wmcell{84.5} & \wmcell{97.8} & \wmcell{64.6} & \wmcell{71.8} & \wmcell{73.8} \\

        V$+$P & $512\times512$ & 100 & \wmcell{\textbf{100}} & \wmcell{99.9} & \wmcell{99.9} & \wmcell{98.2} & \wmcell{99.9} & \wmcell{99.9} & \wmcell{99.9} & \wmcell{99.9} & \wmcell{99.9} & \wmcell{99.9} & \wmcell{99.9} & \wmcell{99.9} & \wmcell{99.8} & \wmcell{99.9} & \wmcell{99.9} & \wmcell{99.8} & \wmcell{49.3} & \wmcell{48.6} & \wmcell{49.6} & \wmcell{49.0} & \wmcell{65.5} & \wmcell{97.1} & \wmcell{82.0} & \wmcell{98.4} & \wmcell{98.2} & \wmcell{98.1} \\
        P$+$V & $512\times512$ & 100 & \wmcell{\textbf{100}} & \wmcell{\textbf{100}} & \wmcell{\textbf{100}} & \wmcell{\textbf{99.2}} & \wmcell{\textbf{100}} & \wmcell{\textbf{100}} & \wmcell{\textbf{100}} & \wmcell{\textbf{100}} & \wmcell{\textbf{100}} & \wmcell{\textbf{100}} & \wmcell{\textbf{100}} & \wmcell{\textbf{100}} & \wmcell{99.9} & \wmcell{\textbf{100}} & \wmcell{\textbf{100}} & \wmcell{\textbf{100}} & \wmcell{49.0} & \wmcell{47.5} & \wmcell{49.6} & \wmcell{49.9} & \wmcell{76.0} & \wmcell{98.0} & \wmcell{96.5} & \wmcell{\textbf{99.6}} & \wmcell{\textbf{99.1}} & \wmcell{\textbf{98.7}} \\

        \textbf{TWICE (ours)} & $512\times512$ & 100 & \wmcell{\textbf{100}} & \wmcell{\textbf{100}} & \wmcell{\textbf{100}} & \wmcell{95.0} & \wmcell{\textbf{100}} & \wmcell{\textbf{100}} & \wmcell{\textbf{100}} & \wmcell{\textbf{100}} & \wmcell{\textbf{100}} & \wmcell{\textbf{100}} & \wmcell{\textbf{100}} & \wmcell{\textbf{100}} & \wmcell{\textbf{100}} & \wmcell{\textbf{100}} & \wmcell{\textbf{100}} & \wmcell{\textbf{100}} & \wmcell{\textbf{94.0}} & \wmcell{\textbf{96.0}} & \wmcell{\textbf{96.0}} & \wmcell{\textbf{96.0}} & \wmcell{90.0} & \wmcell{\textbf{99.1}} & \wmcell{\textbf{100}} & \wmcell{97.0} & \wmcell{96.7} & \wmcell{97.4} \\
        \bottomrule
    \end{tabular}%
    }
\end{table*}

\subsection{Robustness of watermark recovery}
\label{sec:watermark}

We evaluate watermark recovery under diverse attacks $T$ using BitAcc, defined as the fraction of correctly recovered message bits. 
For category-wise comparisons, we evaluate TWICE (WM only) against watermarking baselines on $T(I_{\mathrm{wm}})$, and full TWICE against dual protection baselines on $T(I_{\mathrm{prot}})$.

Regarding fidelity, the proposed method greatly reduces artifacts and increases PSNR by 4.86~dB on average by fine-tuning VINE~\cite{2025-ICLR-VINE}, with detailed fidelity results provided in the supplementary material.

As shown in \cref{tab:watermark}, TWICE (WM only) retains near-perfect BitAcc under most image distortions and achieves $96.7\%$--$99.1\%$ under generative editing, remaining competitive with VINE~\cite{2025-ICLR-VINE}.

The full TWICE further improves watermark recovery under geometric attacks.
It achieves $94.0\%$--$96.0\%$ BitAcc under rotation and cropping, compared with $42.6\%$--$75.2\%$ for Dual Defense~\cite{2024-TIFS-Dualdefense} and approximately $50\%$ for the sequential baselines.
It also maintains $95.0\%$--$100\%$ BitAcc under image distortions and $90.0\%$--$100\%$ under direct generative editing.
Without attacks, TWICE achieves $100\%$ BitAcc from both $I_{\mathrm{wm}}$ and $I_{\mathrm{prot}}$, compared with $97.3\%$ for Dual Defense~\cite{2024-TIFS-Dualdefense}.

Under multi-stage attacks, TWICE achieves $99.1\%$, $97.0\%$, and $97.4\%$ BitAcc on InstructPix2Pix~\cite{2023-CVPR-InstructPix2Pix}, Inpainting~\cite{SD-Inpainting}, and DNAEdit~\cite{2025-NIPS-DNAEdit}, respectively.
The sequential baselines sometimes obtain higher BitAcc under multi-stage than single-stage attacks because preprocessing can weaken their perturbations and reduce the resulting editing damage.
Nevertheless, their vulnerability to direct editing and geometric transformations indicates that independently combining watermarking and perturbation does not provide balanced protection.
Overall, TWICE improves watermark fidelity while preserving robust recovery across diverse attacks.

\begin{table*}[t]
    \centering
    \caption{Editing disruption and cross-model transferability under single- and multi-stage attacks. 
    Each pair reports results of applying only editing / applying JPEG compression and editing sequentially.
    \textbf{TWICE uses InstructPix2Pix~\cite{2023-CVPR-InstructPix2Pix} as surrogate model, making evaluation on InstructPix2Pix~\cite{2023-CVPR-InstructPix2Pix} white-box and evaluation on other editing models black-box.}
    Best performance marked in \textbf{bold}.
    }
    \label{tab:editing_disruption}
    \scriptsize
    \setlength{\tabcolsep}{1.25pt}
    \renewcommand{\arraystretch}{1.15}

    \newcommand{\metric}[2]{%
    #1\,{\fontsize{0.9em}{1em}\selectfont/\,#2}%
    }

    \newcommand{\edgroupsep}{%
        \noalign{\kern-0.5\lightrulewidth
        \hrule height\lightrulewidth
        \kern-0.5\lightrulewidth}}
    \newcommand{\edsection}[1]{%
        \rowcolor[rgb]{0.92,0.90,0.97}%
        \multicolumn{16}{@{}l@{}}{%
            \rule[-0.45ex]{0pt}{2.25ex}%
            \hspace{3pt}\normalfont\itshape #1%
        }\\[-0.2ex]%
    }

    \resizebox{\textwidth}{!}{%
    \begin{tabular}{@{}l*{15}{c}@{}}
        \toprule
        \multirow[c]{2}{*}{\raisebox{-0.5ex}{Method}}
        & \multicolumn{5}{c}{InstructPix2Pix (SDv1.5)~\cite{2023-CVPR-InstructPix2Pix}}
        & \multicolumn{5}{c}{Inpainting (SDv2.1)~\cite{SD-Inpainting}}
        & \multicolumn{5}{c}{DNAEdit (FLUX.1-dev)~\cite{2025-NIPS-DNAEdit}} \\
        \cmidrule(lr){2-6}
        \cmidrule(lr){7-11}
        \cmidrule(lr){12-16}
        & PSNR$\downarrow$ & SSIM$\downarrow$ & LPIPS$\uparrow$ & FID$\uparrow$ & CDS$\downarrow$
        & PSNR$\downarrow$ & SSIM$\downarrow$ & LPIPS$\uparrow$ & FID$\uparrow$ & CDS$\downarrow$
        & PSNR$\downarrow$ & SSIM$\downarrow$ & LPIPS$\uparrow$ & FID$\uparrow$ & CDS$\downarrow$ \\
        \midrule

        \edsection{Proactive Defense}
        PhotoGuard~\pubb{ICML'23}~\cite{2023-ICML-Photoguard}
        & \metric{\textbf{10.81}}{26.27} & \metric{\textbf{0.42}}{0.71} & \metric{\textbf{0.76}}{0.26} & \metric{\textbf{279.12}}{47.03} & \metric{0.09}{0.14}
        & \metric{33.67}{36.95} & \metric{0.94}{0.96} & \metric{0.05}{0.02} & \metric{81.70}{38.90} & \metric{\textbf{-0.03}}{\textbf{-0.02}}
        & \metric{21.91}{20.53} & \metric{0.67}{0.68} & \metric{0.35}{0.35} & \metric{45.49}{47.08} & \metric{0.06}{0.12} \\

        EditShield~\pubb{ECCV'24}~\cite{2024-ECCV-Editshield}
        & \metric{21.51}{24.74} & \metric{0.62}{0.68} & \metric{0.40}{0.29} & \metric{128.86}{68.82} & \metric{0.09}{\textbf{0.08}}
        & \metric{36.72}{37.71} & \metric{0.96}{0.96} & \metric{0.02}{0.02} & \metric{47.75}{30.07} & \metric{-0.02}{-0.01}
        & \metric{23.10}{20.96} & \metric{0.76}{0.70} & \metric{0.27}{0.31} & \metric{37.63}{46.24} & \metric{0.05}{0.12} \\

        DAYN~\pubb{CVPR'24}~\cite{2024-CVPR-DAYN}
        & \metric{17.14}{24.09} & \metric{0.58}{0.70} & \metric{0.42}{0.25} & \metric{90.55}{49.73} & \metric{\textbf{0.05}}{\textbf{0.08}}
        & \metric{35.94}{37.45} & \metric{0.96}{0.96} & \metric{0.03}{0.02} & \metric{51.81}{42.22} & \metric{-0.02}{-0.02}
        & \metric{\textbf{19.58}}{20.08} & \metric{0.65}{0.67} & \metric{0.38}{0.35} & \metric{51.31}{48.13} & \metric{0.13}{0.12} \\

        DIA-R~\pubb{ICCV'25}~\cite{2025-ICCV-DIA}
        & \metric{26.70}{28.43} & \metric{0.75}{0.81} & \metric{0.21}{0.13} & \metric{48.67}{27.71} & \metric{0.10}{0.10}
        & \metric{39.20}{39.66} & \metric{0.97}{0.98} & \metric{0.01}{0.01} & \metric{19.10}{15.74} & \metric{-0.02}{-0.01}
        & \metric{25.06}{21.55} & \metric{0.84}{0.76} & \metric{0.18}{0.24} & \metric{29.83}{41.45} & \metric{0.05}{0.12} \\

        DiffusionGuard~\pubb{ICLR'25}~\cite{2025-ICLR-DiffusionGuard}
        & \metric{17.46}{22.69} & \metric{0.57}{0.65} & \metric{0.44}{0.30} & \metric{125.11}{74.10} & \metric{0.06}{\textbf{0.08}}
        & \metric{35.16}{36.83} & \metric{0.95}{0.96} & \metric{0.04}{0.02} & \metric{82.73}{49.89} & \metric{\textbf{-0.03}}{\textbf{-0.02}}
        & \metric{21.84}{20.19} & \metric{0.71}{0.67} & \metric{0.32}{0.49} & \metric{43.44}{62.70} & \metric{0.05}{0.12} \\

        BlurGuard~\pubb{NeurIPS'25}~\cite{2025-NeurIPS-BlurGuard}
        & \metric{27.44}{27.17} & \metric{0.81}{0.79} & \metric{0.17}{0.17} & \metric{42.18}{39.18} & \metric{0.15}{0.10}
        & \metric{39.13}{37.73} & \metric{0.98}{0.97} & \metric{0.01}{0.01} & \metric{24.05}{29.23} & \metric{0.00}{-0.01}
        & \metric{24.72}{\textbf{17.12}} & \metric{0.85}{\textbf{0.52}} & \metric{0.15}{0.35} & \metric{29.01}{49.22} & \metric{\textbf{0.04}}{\textbf{0.11}} \\

        PCA~\pubb{TIFS'25}~\cite{2025-TIFS-PCA}
        & \metric{12.41}{\textbf{22.21}} & \metric{0.46}{\textbf{0.57}} & \metric{0.66}{\textbf{0.50}} & \metric{197.68}{\textbf{76.84}} & \metric{0.09}{0.14}
        & \metric{\textbf{31.82}}{\textbf{34.32}} & \metric{\textbf{0.93}}{\textbf{0.94}} & \metric{\textbf{0.07}}{\textbf{0.05}} & \metric{\textbf{113.21}}{\textbf{70.97}} & \metric{\textbf{-0.03}}{\textbf{-0.02}}
        & \metric{20.21}{19.36} & \metric{\textbf{0.51}}{\textbf{0.55}} & \metric{\textbf{0.47}}{\textbf{0.59}} & \metric{\textbf{55.37}}{\textbf{67.11}} & \metric{0.06}{\textbf{0.11}} \\

        DiffVax~\pubb{ICLR'26}~\cite{2026-ICLR-Diffvax}
        & \metric{31.18}{29.52} & \metric{0.94}{0.87} & \metric{0.05}{0.07} & \metric{9.04}{15.13} & \metric{0.15}{0.15}
        & \metric{35.00}{34.86} & \metric{0.98}{0.97} & \metric{0.02}{0.02} & \metric{33.43}{31.92} & \metric{0.00}{-0.01}
        & \metric{27.38}{22.76} & \metric{0.91}{0.79} & \metric{0.09}{0.48} & \metric{22.37}{54.04} & \metric{0.12}{0.12} \\

        \edgroupsep
        \edsection{Dual Protection}
        Dual Defense~\pubb{TIFS'24}~\cite{2024-TIFS-Dualdefense}
        & \metric{22.69}{22.79} & \metric{0.67}{0.68} & \metric{0.19}{0.23} & \metric{46.93}{54.42} & \metric{0.08}{0.08}
        & \metric{34.74}{34.54} & \metric{0.97}{0.97} & \metric{0.03}{0.03} & \metric{39.53}{43.61} & \metric{\textbf{-0.03}}{\textbf{-0.03}}
        & \metric{\textbf{17.79}}{\textbf{17.60}} & \metric{0.64}{0.62} & \metric{0.43}{0.52} & \metric{\textbf{63.91}}{\textbf{68.18}} & \metric{0.13}{0.13} \\

        V$+$P
        & \metric{\textbf{11.64}}{26.65} & \metric{0.43}{0.74} & \metric{0.72}{0.21} & \metric{\textbf{246.43}}{40.79} & \metric{0.08}{0.10}
        & \metric{33.57}{36.91} & \metric{0.94}{0.96} & \metric{0.05}{0.02} & \metric{82.27}{39.16} & \metric{-0.02}{\textbf{-0.03}}
        & \metric{19.94}{20.27} & \metric{0.61}{0.67} & \metric{0.41}{0.35} & \metric{54.38}{47.59} & \metric{0.11}{\textbf{0.12}} \\

        P$+$V
        & \metric{12.01}{26.89} & \metric{0.44}{0.74} & \metric{0.70}{0.20} & \metric{240.12}{37.37} & \metric{0.09}{0.09}
        & \metric{33.65}{36.84} & \metric{0.94}{0.96} & \metric{0.05}{0.02} & \metric{80.49}{40.03} & \metric{-0.02}{-0.02}
        & \metric{20.15}{20.34} & \metric{0.61}{0.68} & \metric{0.40}{0.35} & \metric{53.99}{47.83} & \metric{0.11}{\textbf{0.12}} \\

        \textbf{TWICE (ours)}
        & \metric{15.36}{\textbf{16.20}} & \metric{\textbf{0.41}}{\textbf{0.44}} & \metric{\textbf{0.64}}{\textbf{0.61}} & \metric{163.75}{\textbf{126.44}} & \metric{\textbf{0.06}}{\textbf{0.06}}
        & \metric{\textbf{32.38}}{\textbf{33.50}} & \metric{\textbf{0.92}}{\textbf{0.92}} & \metric{\textbf{0.08}}{\textbf{0.07}} & \metric{112.98}{\textbf{80.52}} & \metric{-0.02}{-0.02}
        & \metric{18.56}{17.97} & \metric{\textbf{0.37}}{\textbf{0.36}} & \metric{\textbf{0.65}}{\textbf{0.64}} & \metric{62.19}{61.07} & \metric{\textbf{0.07}}{\textbf{0.12}} \\

        \bottomrule
    \end{tabular}%
    }
\end{table*}

\subsection{Editing disruption of perturbation}

We evaluate editing disruption under direct generative editing~\cite{2023-CVPR-InstructPix2Pix,SD-Inpainting,2025-NIPS-DNAEdit} and a two-stage attack consisting of JPEG compression followed by editing~\cite{2023-CVPR-InstructPix2Pix,SD-Inpainting,2025-NIPS-DNAEdit}.
For an attack pipeline $T(\cdot)$, PSNR, SSIM, and LPIPS compare $T(I_{\mathrm{ori}})$ with $T(I_{\mathrm{prot}})$, while FID measures their distributional difference and CDS evaluates instruction alignment.

As shown in \cref{tab:editing_disruption,fig:editing_qualitative}, TWICE achieves competitive disruption on its InstructPix2Pix (SDv1.5)~\cite{2023-CVPR-InstructPix2Pix} surrogate and transfers effectively to Inpainting (SDv2.1)~\cite{SD-Inpainting} and FLUX-based DNAEdit~\cite{2025-NIPS-DNAEdit}.
Under direct InstructPix2Pix editing, TWICE achieves the lowest SSIM of $0.41$, while remaining competitive in the other metrics.
After JPEG preprocessing, it achieves the best result across all five metrics, including an LPIPS of $0.61$ and an FID of $126.44$.

TWICE also shows strong black-box transferability.
On Inpainting, it achieves the best SSIM and LPIPS under both direct and two-stage attacks, together with the best or near-best FID.
On DNAEdit, it obtains the highest LPIPS of $0.65/0.64$ and the lowest SSIM of $0.37/0.36$ under direct/two-stage attacks.

TWICE remains effective under JPEG compression across all three editing methods.
Its LPIPS changes only from $0.64$ to $0.61$ on InstructPix2Pix~\cite{2023-CVPR-InstructPix2Pix}, from $0.08$ to $0.07$ on Inpainting~\cite{SD-Inpainting}, and from $0.65$ to $0.64$ on DNAEdit~\cite{2025-NIPS-DNAEdit}.
In contrast, PhotoGuard~\cite{2023-ICML-Photoguard} decreases from $0.76$ to $0.26$ on InstructPix2Pix~\cite{2023-CVPR-InstructPix2Pix}, indicating substantially weaker compression robustness.
The qualitative results in \cref{fig:editing_qualitative} further show that many baseline edits become visually closer to the unprotected results after JPEG preprocessing, whereas TWICE continues to induce visible appearance, structural, or instruction-related failures across editors.

\newsavebox{\qualrowbox}
\newlength{\qualimagewidth}
\newlength{\qualmethodwidth}
% Fill almost the entire double-column width while preserving aspect ratio.
\setlength{\qualimagewidth}{0.94\textwidth}
% One original-image column plus twelve method columns.
\setlength{\qualmethodwidth}{\dimexpr\qualimagewidth/13\relax}

\newcommand{\qualcrop}[3]{%
    \sbox{\qualrowbox}{\includegraphics[width=\qualimagewidth]{#1}}%
    \begin{tikzpicture}[baseline=(current bounding box.center)]
        \clip (0,0) rectangle (\wd\qualrowbox,#3\ht\qualrowbox);
        \node[anchor=south west,inner sep=0]
            at (0,-#2\ht\qualrowbox) {\usebox{\qualrowbox}};
    \end{tikzpicture}%
}

\newcommand{\qualmethodheader}{%
    \begingroup
    \setlength{\tabcolsep}{0pt}%
    \renewcommand{\arraystretch}{1.0}%
    \tiny
    \begin{tabular}{@{}*{13}{>{\centering\arraybackslash}p{\qualmethodwidth}}@{}}
        Clean &
        PhotoGuard &
        EditShield &
        DAYN &
        DIA-R &
        \scalebox{0.85}[1]{DiffusionGuard} &
        BlurGuard &
        PCA &
        DiffVax &
        Dual Defense &
        V$+$P &
        P$+$V &
        TWICE (ours)
    \end{tabular}%
    \endgroup
}

\begin{figure*}[t]
    \begingroup
    \scriptsize
    \setlength{\tabcolsep}{0pt}
    \renewcommand{\arraystretch}{1.0}
    
    \resizebox{\textwidth}{!}{%
    \begin{tabular}{@{}r@{\hspace{1pt}}c@{}}
        & \qualmethodheader \\[0pt]
    
        S & \qualcrop{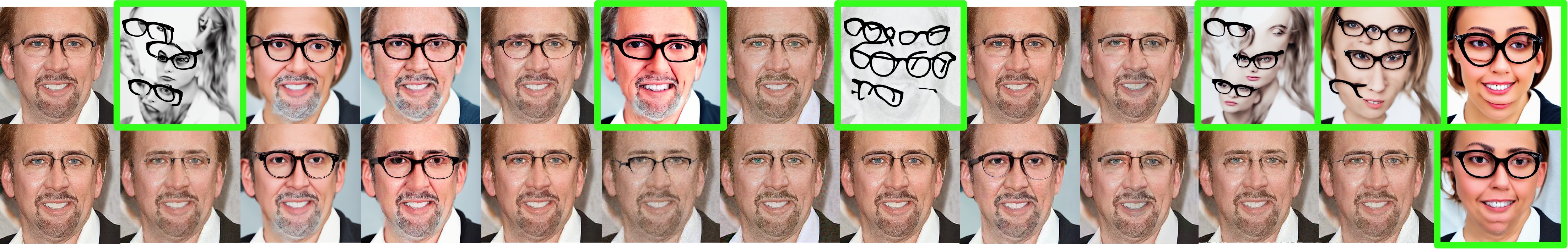}{0.50}{0.50} \\
        M & \qualcrop{Figure/edit/Pix2Pix.jpg}{0.00}{0.50} \\
        & \parbox{\qualimagewidth}{\centering\scriptsize
          (a) InstructPix2Pix (SDv1.5). Editing Prompt: "Put glasses on this person."} \\
    
        S & \qualcrop{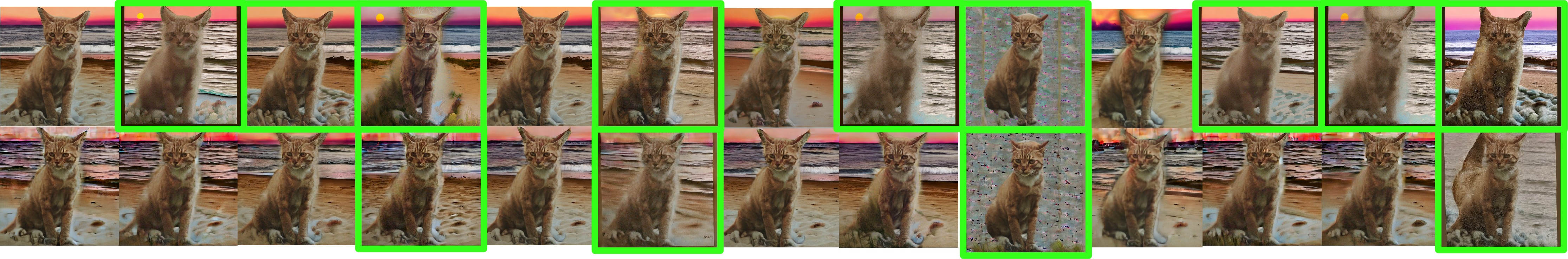}{0.50}{0.50} \\
        M & \qualcrop{Figure/edit/Inpainting.jpg}{0.00}{0.50} \\
        & \parbox{\qualimagewidth}{\centering\scriptsize
          (b) Inpainting (SDv2.1). Editing Prompt: "Change the background to a seaside sunset."} \\
    
        S & \qualcrop{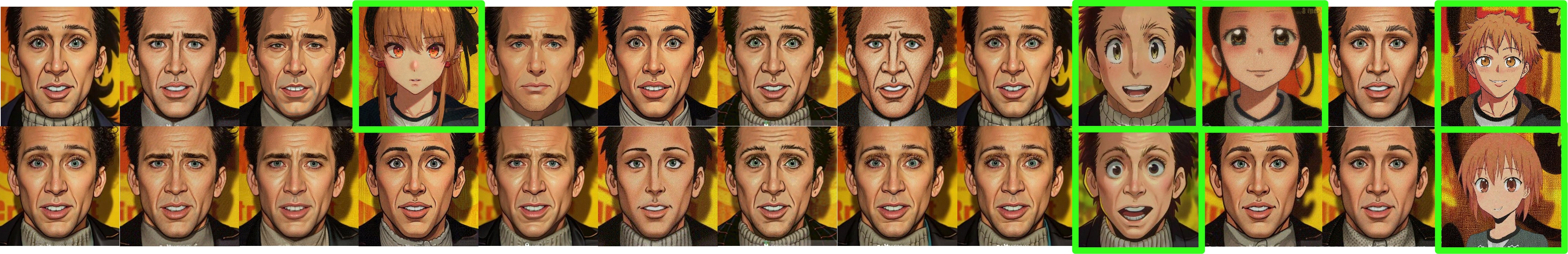}{0.50}{0.50} \\
        M & \qualcrop{Figure/edit/DNAEDit.jpg}{0.00}{0.50} \\
        & \parbox{\qualimagewidth}{\centering\scriptsize
          (c) DNAEdit (FLUX.1-dev). Editing Prompt: "Convert to anime style."}
    \end{tabular}%
    }
    \endgroup

    \caption{Qualitative comparison of TWICE and baseline methods in editing disruption under single- and multi-stage attacks.
    S and M denote single- and multi-stage attacks, respectively, with S applying only generative editing and M sequentially applying JPEG compression and generative editing.
    Clean denotes the original image. Green boxes highlight regions where editing is successfully disrupted.}
    \label{fig:editing_qualitative}
\end{figure*}

\subsection{Performance under removal attacks}

\begin{table}[t]
    \centering
    \caption{Performance under targeted multi-stage removal attacks.
    $ I'_{\mathrm{usable}}$ denotes over all usable outputs, including Type II/III editing failures and successful edits.}
    \label{tab:adaptive_attacks}

    \footnotesize
    \setlength{\tabcolsep}{0.8pt}
    \renewcommand{\arraystretch}{1.08}
    \newcommand{\atkarr}{\mathord{\rightarrow}}

    \resizebox{\columnwidth}{!}{%
    \begin{tabular}{@{}ll*{6}{c}@{}}
        \toprule
        \multirow[c]{2}{*}{Target}
        & \multirow[c]{2}{*}{Attack}
        & \multicolumn{4}{c}{Editing Disruption}
        & \multicolumn{2}{c}{Watermark BitAcc$\uparrow$ (\%)} \\
        \cmidrule(lr){3-6}
        \cmidrule(lr){7-8}
        &
        & PSNR$\downarrow$
        & SSIM$\downarrow$
        & CDS$\downarrow$
        & \shortstack{Type I(\%)}
        & \shortstack{$I_\mathrm{prot}$}
        & \shortstack{$I'_\mathrm{usable}$} \\
        \midrule

        None
        & $\mathrm{I_{\mathrm{prot}} \atkarr E}$
        & 14.58
        & 0.34
        & 0.08
        & 63\%
        & \textbf{100.0}
        & \textbf{98.3} \\
        \midrule

        \multirow[c]{3}{*}{Perturbation}
        & $\mathrm{I_{\mathrm{prot}} \atkarr \mathrm{GP} \atkarr E}$
        & 18.19
        & 0.51
        & 0.11
        & 17\%
        & 92.9
        & 88.3 \\

        & $\mathrm{I_{\mathrm{prot}} \atkarr LP\atkarr E}$
        & 22.79
        & 0.69
        & 0.12
        & 3\%
        & \textbf{100.0}
        & 97.3 \\

        & $\mathrm{I_{\mathrm{prot,L}}} \atkarr \mathrm{E}\atkarr \mathrm{HF_{0.5}}$
        & 20.49
        & 0.47
        & 0.11
        & 5\%
        & \textbf{100.0}
        & 95.2 \\
        \midrule

        \multirow[c]{3}{*}{Watermark}
        & $\mathrm{I_{\mathrm{prot}}} \atkarr \mathrm{HP}\atkarr \mathrm{E}$
        & 14.67
        & 0.31
        & 0.05
        & \textbf{84\%}
        & 69.0
        & 58.3 \\

        & $\mathrm{I_{\mathrm{prot}}} \atkarr \mathrm{CR}\atkarr \mathrm{E}$
        & 16.53
        & \textbf{0.22}
        & 0.06
        & 58\%
        & 62.9
        & 66.1 \\

        & $\mathrm{I_{\mathrm{prot}}}\atkarr \mathrm{E}\atkarr \mathrm{CR}$
        & \textbf{13.93}
        & 0.31
        & 0.07
        & 74\%
        & \textbf{100.0}
        & 63.3 \\
        \midrule

        \multirow[c]{2}{*}{Both}
        & $\mathrm{I_{\mathrm{prot}}}\atkarr \mathrm{GP}\atkarr \mathrm{E}\atkarr \mathrm{CR}$
        & 16.67
        & 0.44
        & 0.09
        & 67\%
        & 92.9
        & 73.4 \\

        & $\mathrm{I_{\mathrm{prot,L}}} \atkarr \mathrm{CR}\atkarr \mathrm{E}\atkarr \mathrm{HF_{0.5}}$
        & 18.23
        & 0.37
        & \textbf{0.03}
        & 3\%
        & 68.9
        & 71.9 \\

        \bottomrule
    \end{tabular}%
    }
\end{table}

% A 2-by-2 panel with column and row labels.
\newcommand{\qualpanelleft}[4]{%
    \begin{tikzpicture}
        \node[inner sep=0] (img)
            {\includegraphics[width=#1]{#2}};

        \node[anchor=south, font=\scriptsize]
            at ($(img.north west)!0.25!(img.north east)$) {#3};
        \node[anchor=south, font=\scriptsize]
            at ($(img.north west)!0.75!(img.north east)$) {#4};

        \node[anchor=east, font=\scriptsize]
            at ($(img.south west)!0.75!(img.north west)$) {Unedited};
        \node[anchor=east, font=\scriptsize]
            at ($(img.south west)!0.25!(img.north west)$) {Edited};
    \end{tikzpicture}%
}

We examine a central property of dual protection: whether one protection mechanism remains effective when the other is substantially weakened.
As shown in \cref{tab:adaptive_attacks}, we consider targeted multi-stage attacks against the adversarial perturbation, the watermark, or both.
Editing disruption is measured relative to unprotected edits using PSNR, SSIM, CDS, and the proportion of Type I outputs.
Watermark recovery is evaluated by BitAcc before editing and on Type II and III outputs, which may remain usable and therefore require traceability.
Here, $\mathrm{E}$, $\mathrm{GP}$, $\mathrm{LP}$, $\mathrm{HP}$, $\mathrm{CR}$, and $\mathrm{HF}_{0.5}$ denote InstructPix2Pix editing~\cite{2023-CVPR-InstructPix2Pix}, GrIDPure purification~\cite{2024-CVPR-GrIDPure}, Gaussian low-pass filtering, Gaussian high-pass filtering, CtrlRegen~\cite{2025-ICLR-CtrlRegen}, and high-frequency fusion with weight $0.5$, respectively.
Attack pipelines are applied from left to right.

\textbf{Perturbation-targeted removal attacks.}
When the adversarial perturbation is weakened, editing disruption decreases, but the watermark continues to provide traceability.
Specifically, GrIDPure purification and Gaussian low-pass filtering reduce the Type-I rate from $63\%$ to $17\%$ and $3\%$, respectively, indicating that more edited outputs become visually usable.
Nevertheless, TWICE retains BitAcc values of $88.3\%$ and $97.3\%$ on the corresponding Type II--III outputs.
Similarly, editing the low-frequency component and restoring high-frequency information reduces the Type-I rate to $5\%$, while preserving $95.2\%$ BitAcc.
Thus, even when perturbation-based disruption is largely removed, the watermark remains available for tracing.

\textbf{Watermark-targeted removal attacks.}
When watermark recovery is weakened, the perturbation continues to disrupt editing.
Gaussian high-pass filtering reduces Type II-III BitAcc to $58.3\%$, yet $84\%$ of the edited outputs remain Type I.
CtrlRegen reduces watermark recovery to $66.1\%$ when applied before editing and $63.3\%$ when applied after editing, while the corresponding Type-I rates remain $58\%$ and $74\%$.
These results show that weakening the watermark does not eliminate the perturbation-provided protection.

\textbf{Dual-targeted removal attacks.}
Attacking both signals simultaneously is more challenging, but neither protection is completely eliminated.
The GrIDPure, editing, CtrlRegen pipeline retains a Type I rate of $67\%$ and achieves $73.4\%$ BitAcc on Type II-III outputs.
For the low-frequency CtrlRegen pipeline, the Type I rate decreases to $3\%$, but the low CDS of $0.03$ indicates substantial instruction misalignment, while BitAcc remains $71.9\%$.

Overall, the two signals provide complementary protection: the watermark supports traceability when adversarial disruption is weakened, while the perturbation continues to impede editing when watermark recovery degrades.

\begin{table}[t]
    \centering
    \caption{Component ablation of TWICE.
        % $\checkmark$ and $\times$ indicate enabled and disabled modules.
        % Type I denotes unusable edited outputs.
        Usable BitAcc is measured over all usable edited outputs, including visually natural outputs that deviate from the editing instruction.
        DSR is reported for direct editing / editing after JPEG preprocessing.
    }
    \label{tab:component_ablation}

    \scriptsize
    \setlength{\tabcolsep}{1.2pt}
    \renewcommand{\arraystretch}{1.10}

    \resizebox{\columnwidth}{!}{%
    \begin{tabular}{@{}ccc*{5}{c}@{}}
        \toprule
        \raisebox{1ex}{Mask}
        & \raisebox{1ex}{Distortion layer}
        & \raisebox{1ex}{SFGC}
        & \shortstack{$I'_\mathrm{usable}$\\BitAcc$\uparrow$}
        & \shortstack{Geom.\\BitAcc$\uparrow$}
        & \shortstack{Type I\\(\%)$\uparrow$}
        & \shortstack{{\scriptsize PSNR/SSIM}\\$\downarrow$}
        & \shortstack{DSR\\(\%)$\uparrow$} \\
        \midrule

        $\times$ & $\checkmark$ & $\checkmark$
        & 91.3
        & \textbf{95.0}
        & 25
        & 15.03/0.388
        & 78/65 \\

        $\checkmark$ & $\times$ & $\checkmark$
        & 69.7
        & 49.2
        & \textbf{44}
        & \textbf{13.48}/\textbf{0.364}
        & \textbf{86}/66 \\

        $\checkmark$ & $\checkmark$ & $\times$
        & 91.6
        & 91.5
        & 39
        & 15.23/0.398
        & 71/66 \\

        \midrule

        $\checkmark$ & $\checkmark$ & $\checkmark$
        & \textbf{95.3}
        & 91.2
        & 40
        & 15.35/0.405
        & 83/\textbf{75} \\

        \bottomrule
    \end{tabular}
    }
\end{table}

\subsection{Ablation Studies}

\textbf{Component ablation.}
As shown in \cref{tab:component_ablation}, removing the image-specific mask increases geometric BitAcc from $91.2\%$ to $95.0\%$ but reduces Case II-III BitAcc from $95.3\%$ to $91.3\%$, confirming its role in limiting signal interference.
Removing the distortion layer reduces geometric BitAcc to $49.2\%$ and multi-stage DSR from $75\%$ to $66\%$.
Without SFGC, direct DSR decreases from $83\%$ to $71\%$, while Case II-III BitAcc decreases to $91.6\%$.
Together, the three components balance editing disruption, transformation robustness, and watermark recovery.

\begin{figure}[t]
    \centering

    \includegraphics[width=\columnwidth]{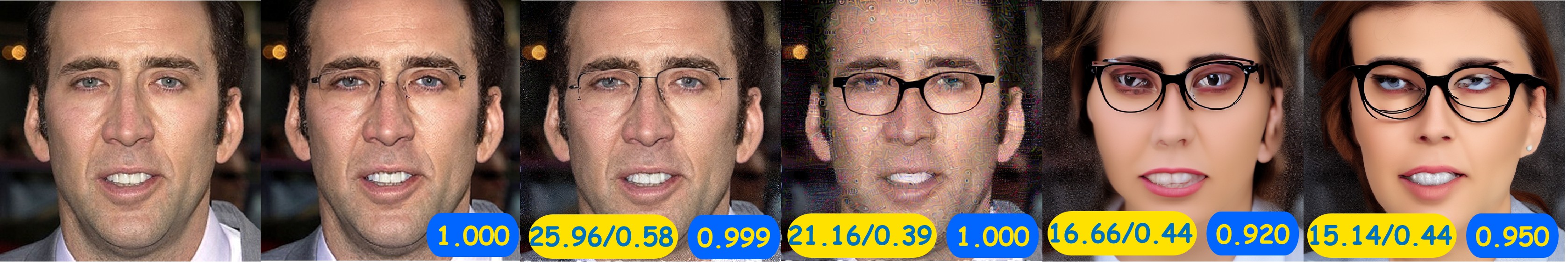}

    \par\vspace{2pt}

    % Titles corresponding to the six image columns
    \begingroup
    \scriptsize
    \setlength{\tabcolsep}{0pt}
    \begin{tabular}{
        @{}
        *{6}{
            >{\centering\arraybackslash}
            p{\dimexpr\columnwidth/6\relax}
        }
        @{}
    }
        Clean
        & Clean Edit
        & FFT
        & Pixel
        & DWT
        & DCT (ours)
    \end{tabular}
    \endgroup

    \caption{
        \textbf{Embedding domain ablation.}
        Watermarks and adversarial perturbations are embedded
        in the FFT, pixel, DWT, or DCT domain.
        Clean and Clean Edit denote the original image and the editing, respectively.
        Overlaid values report PSNR/SSIM against Clean Edit (left) and per-image BitAcc (right).
    }
    \label{fig:domain_ablation}
\end{figure}

\textbf{Embedding domain.}
As illustrated in \cref{fig:domain_ablation}, FFT and pixel-domain embedding produce limited structural disruption, whereas DWT and DCT cause larger editing deviations.
DCT achieves a PSNR of $15.14$~dB and a BitAcc of $0.950$, outperforming the $0.920$ BitAcc of DWT and providing the best balance between disruption and traceability.

\section{Conclusion}

In this work, we proposed TWICE, a dual-protection framework that unifies proactive editing disruption and post-editing traceability.
TWICE reduces signal interference by embedding watermarks in stable low-frequency components and allocating adversarial perturbations to high-frequency coefficients with weaker watermark residuals.
A differentiable distortion layer improves robustness to attacks, while SFGC coordinates the gradients of the two objectives.
Extensive experiments on image processing, geometric transformations, and SD- and FLUX-based editors demonstrate robust watermark recovery, cross-model transferability of editing disruption, and compression robustness.
Targeted removal attacks further show that either signal remains effective when the other is weakened.

% \section*{LLM Usage Statement}
% We used OpenAI ChatGPT and Codex to assist with English drafting and revision, LaTeX formatting, and consistency checks of the manuscript. This assistance included the abstract, related work, method descriptions, experimental analysis, and conclusion.
{
    \small
    \bibliographystyle{ieeenat_fullname}
    \bibliography{ref}
}

\clearpage
\setcounter{page}{1}

\maketitlesupplementary

This supplementary material consists of two sections.
Section~\ref{sec:supp_method} provides implementation details of TWICE, including LFWE training, adaptive perturbation-mask learning, distortion layer, and spatial-frequency gradient coordination.
Section~\ref{sec:supp_results} presents the detailed experimental setup and additional quantitative, qualitative, and ablation results.

\section{Proposed Method}
\label{sec:supp_method}

\subsection{LFWE Fine-Tuning Objective}

We initialize LFWE from the pretrained VINE-R model, which consists of an SD-Turbo-based message-conditioned encoder and a ConvNeXt watermark decoder. 
During fine-tuning, we freeze all parameters except the four skip-convolution modules in the VAE decoder:
\texttt{skip\_conv\_1}, \texttt{skip\_conv\_2},
\texttt{skip\_conv\_3}, and \texttt{skip\_conv\_4}.
This lightweight adaptation aligns VAE reconstruction with the low-frequency input distribution while retaining the pretrained watermarking capability.

The LFWE objective combines image-fidelity and message-recovery losses with boundary, continuity, and parameter regularization:
\begin{equation}
\begin{aligned}
\mathcal{L}_{\mathrm{LFWE}}
={}&
\mathcal{L}_{\mathrm{MSE}}
\left(I_{\mathrm{ori},L}, I_{\mathrm{wm},L}\right)
+
\mathcal{L}_{\mathrm{BCE}}
\left(\hat{w}, w\right)
\\
&+
\lambda_{\mathrm{bd}}\mathcal{L}_{\mathrm{bd}}
+
\lambda_{\mathrm{cont}}\mathcal{L}_{\mathrm{cont}}
+
\lambda_{\mathrm{id}}\mathcal{L}_{\mathrm{id}}.
\end{aligned}
\end{equation}

where $\lambda_{\mathrm{bd}}$, $\lambda_{\mathrm{cont}}$, and
$\lambda_{\mathrm{id}}$ control the corresponding regularization terms.

The image-fidelity loss is defined as
\begin{equation}
\mathcal{L}_{\mathrm{MSE}}\left(I_{\mathrm{ori},L}, I_{\mathrm{wm},L}\right)
=
\frac{1}{3HW}
\left\|
I_{\mathrm{wm},L}-I_{\mathrm{ori},L}
\right\|_F^2,
\label{eq:supp_lfwe_mse}
\end{equation}
where $H$ and $W$ denote the image height and width, respectively.
This loss penalizes the energy of the watermark residual and preserves image fidelity.

The message-recovery loss is defined as
\begin{equation}
\mathcal{L}_{\mathrm{BCE}}(\hat{w}, w)
=
-\frac{1}{B}
\sum_{j=1}^{B}
\left[
w_j\log\hat{w}_j
+
(1-w_j)\log(1-\hat{w}_j)
\right],
\label{eq:supp_lfwe_bce}
\end{equation}
where $\hat{w}=D(I_{\mathrm{wm}})\in[0,1]^B$ is the extracted watermark, and $B$ is the message length.
This binary cross-entropy loss preserves the recoverability of the message from the watermarked image.

The boundary loss is defined as
\begin{equation}
\mathcal{L}_{\mathrm{bd}}
=
\frac{
\sum_{d\in\mathcal{D}}\alpha_dE_d
}{
\sum_{d\in\mathcal{D}}\alpha_d
},
\label{eq:supp_boundary_loss}
\end{equation}
where $\mathcal{D}=\{L,T,R,B\}$ denotes the left, top, right, and bottom image boundaries, respectively, and $\alpha_d$ is the directional weight assigned to boundary $d$.
For each boundary $d\in\mathcal{D}$, $E_d$ denotes the mean absolute watermark residual over all RGB values within the $b_{\mathrm{bd}}$-pixel-wide region
adjacent to boundary $d$.
We use $b_{\mathrm{bd}}=16$ and $(\alpha_L,\alpha_T,\alpha_R,\alpha_B)=(1,1,3,3)$.
This loss suppresses large watermark residuals near the image boundaries,
reducing artifacts caused by resize-and-residual reconstruction.

The continuity loss is defined as
\begin{equation}
\mathcal{L}_{\mathrm{cont}}
=
\frac{
\sum_{d\in\mathcal{D}}\alpha_dJ_d
}{
\sum_{d\in\mathcal{D}}\alpha_d
},
\label{eq:supp_continuity_loss}
\end{equation}
where $\mathcal{D}$ and $\alpha_d$ follow the definitions in
Eq.~\eqref{eq:supp_boundary_loss}.
For each boundary $d\in\mathcal{D}$, $J_d$ denotes the mean absolute
one-pixel difference in the watermark residual between the boundary pixels
and their immediately adjacent interior pixels, averaged over all RGB
channels and spatial positions along that boundary.
Unlike $\mathcal{L}_{\mathrm{bd}}$, which suppresses residual magnitude
within the boundary regions, $\mathcal{L}_{\mathrm{cont}}$ penalizes abrupt
residual changes near the image boundaries.

The identity regularizer is defined as
\begin{equation}
\mathcal{L}_{\mathrm{id}}
=
\frac{1}{4}
\sum_{k=1}^{4}
\operatorname{mean}
\left[
\left(
\frac{\theta_k-\theta_k^0}{s_k}
\right)^2
\right],
\label{eq:supp_identity_loss}
\end{equation}
where $\theta_k$ and $\theta_k^0$ denote the current and pretrained
parameters of the $k$-th trainable skip-convolution module, respectively, and
\begin{equation}
s_k
=
\max
\left(
\operatorname{mean}\left|\theta_k^0\right|,
10^{-6}
\right)
\end{equation}
normalizes parameter variations across modules.
This regularizer limits parameter drift from their pretrained values while allowing adaptation to low-frequency inputs.

\subsection{Adaptive Mask Learning}

This section details how the image-specific perturbation mask $\bm M'_H$ is derived from the predefined high-frequency candidate mask
$\bm M_H$.

First, we construct a normalized high-frequency leakage map to measure the
watermark residual magnitude at each candidate coefficient. 
Given $\bm R_{\mathrm{wm}}=I_{\mathrm{wm}}-I_{\mathrm{ori}}$, the map is defined as
\begin{equation}
\bm A
=
\frac{
\bm M_H\odot
\left|\operatorname{DCT}(\bm R_{\mathrm{wm}})\right|
}{
\max\!\left(
\left\|
\bm M_H\odot
\operatorname{DCT}(\bm R_{\mathrm{wm}})
\right\|_{\infty},
\epsilon
\right)
},
\label{eq:residual_map}
\end{equation}
where $\bm M_H$ is the predefined high-frequency candidate mask and
$\epsilon$ ensures numerical stability.
Each $A_i$ represents the normalized residual magnitude at candidate coefficient $i$, with smaller values indicating weaker watermark leakage and thus greater suitability for perturbation injection.

Second, we optimize a continuous selection mask to favor coefficients with
weaker watermark residuals. Let
$\mathcal H=\{i\mid M_{H,i}=1\}$ denote the candidate coefficient set and
$N_H=|\mathcal H|$ its size. 
For the learnable mask logits $\bm\Omega$, the soft
mask is defined as
\begin{equation}
\bm S
=
\bm M_H\odot\sigma(\bm\Omega),
\label{eq:supp_soft_mask}
\end{equation}
where $\sigma(\cdot)$ is the sigmoid function. 
Let $k$ be the target number
of selected coefficients and $d_0=k/N_H$ the corresponding selection density. 
The mask-learning objective combines leakage, density, binarization, and smoothness losses:
\begin{equation}
\mathcal L_{\mathrm{mask}}
=
\lambda_{\mathrm{leak}}\mathcal L_{\mathrm{leak}}
+
\lambda_{\mathrm{den}}\mathcal L_{\mathrm{den}}
+
\lambda_{\mathrm{bin}}\mathcal L_{\mathrm{bin}}
+
\lambda_{\mathrm{tv}}\mathcal L_{\mathrm{tv}},
\label{eq:supp_mask_objective}
\end{equation}
where $\lambda_{\mathrm{leak}}$, $\lambda_{\mathrm{den}}$,
$\lambda_{\mathrm{bin}}$, and $\lambda_{\mathrm{tv}}$ control the
corresponding loss terms.

The leakage loss is defined as
\begin{equation}
\mathcal L_{\mathrm{leak}}
=
\frac{
\sum_{i\in\mathcal H}S_iA_i
}{
\max\!\left(
\sum_{i\in\mathcal H}S_i,
\epsilon
\right)
}.
\label{eq:supp_leakage_loss}
\end{equation}
This loss assigns lower costs to candidate coefficients with weaker watermark residuals.
% It favors high-frequency coefficients with weaker watermark leakage.

The density loss is defined as
\begin{equation}
\mathcal L_{\mathrm{den}}
=
\left(
\frac{1}{N_H}
\sum\nolimits_{i\in\mathcal H}S_i
-
d_0
\right)^2.
\label{eq:supp_density_loss}
\end{equation}
This loss maintains the target selection density and prevents the soft mask
from collapsing toward zero.

The binarization loss is defined as
\begin{equation}
\mathcal L_{\mathrm{bin}}
=
\frac{1}{N_H}
\sum\nolimits_{i\in\mathcal H}
S_i(1-S_i).
\label{eq:supp_binary_loss}
\end{equation}
This loss encourages the continuous selection scores to approach zero or
one.

The smoothness loss is defined as
\begin{equation}
\mathcal L_{\mathrm{tv}}
=
\operatorname{TV}(\bm S),
\label{eq:supp_tv_loss}
\end{equation}
where $\operatorname{TV}(\bm S)$ denotes the total variation over the DCT
coefficient layout. This loss suppresses unnecessary local variations
between adjacent coefficients.

Finally, we convert the optimized soft mask into a fixed-size binary mask
using global top-$k$ selection. The selected coefficient set is
\begin{equation}
\mathcal K
=
\operatorname{TopK}_{i\in\mathcal H}(S_i,k),
\label{eq:supp_topk}
\end{equation}
and the final binary perturbation mask is defined as
\begin{equation}
M'_{H,i}
=
\begin{cases}
1, & i\in\mathcal K,\\
0, & \text{otherwise}.
\end{cases}
\label{eq:supp_binary_mask}
\end{equation}
The resulting mask $\bm M'_H$ retains exactly $k$ candidate coefficients
and remains fixed during subsequent DCT-domain perturbation optimization.

\subsection{Details of distortion layer}

To improve robustness, we optimize the editing-disruption and watermark-recovery
objectives over multiple transformed views.
The distortion layer includes image distortions (JPEG compression, Gaussian noise, Gaussian blur, and brightness and contrast adjustments), geometric transformations (cropping and rotation), and a differentiable
single-step approximation of InstructPix2Pix~\cite{2023-CVPR-InstructPix2Pix}.

For conventional image distortions, we use JPEG quality factors $25$, $58$, $90$, Gaussian noise standard deviations $0.02$, $0.09$, $0.16$, Gaussian blur standard deviations $0.60$, $1.55$, $2.50$ pixels, additive brightness offsets $-0.25$, $0$, $0.25$ and contrast factors $0.6$, $1.0$, $1.4$. Noise standard deviations and brightness offsets are defined on images scaled to $[-1,1]$.
For geometric transformations, we use center crop ratios $0.80$, $0.90$, $0.95$ and rotation angles
$\pm 2^\circ$, $\pm 5^\circ$, $\pm 10^\circ$. 

\textbf{Editing-disruption optimization.}
At each optimization step, we sample two image-distortion views and four geometric-transformation views. 
For each sampled view, we obtain a transformed protected image $I_{\mathrm{prot},\nu}'$.
To compute the view-specific editing-disruption loss, we encode $I'_{\mathrm{prot},\nu}$ with the InstructPix2Pix VAE and use its U-Net to estimate the guidance signal at four independently sampled diffusion timesteps.
The losses from all sampled views are then weighted and aggregated to obtain the total editing-disruption objective $\mathcal{L}_{\delta}$.

\textbf{Watermark-recovery optimization.}
At each optimization step, we sample four geometric-transformation views and one differentiable editing view. 
For each view, the transformed protected image is processed by the frozen watermark decoder $D$.
The decoded watermark is compared with the target message $w$ using the binary cross-entropy loss. 
The losses from all sampled views are then weighted and aggregated to obtain the total watermark-recovery objective $\mathcal{L}_{\mathrm{wm}}$.

The transformation parameters and random noise used for paired images are
kept identical whenever two branches are compared.
Therefore, the editing-disruption objective measures the additional disruption caused by the perturbation, while the watermark-recovery objective measures whether
the watermark remains recoverable under the sampled transformations.

\textbf{Differentiable InstructPix2Pix surrogate.}
The InstructPix2Pix editing view is implemented as a single differentiable encode--noise--denoise--decode step. 
Given an original image $I_\mathrm{ori}$, the VAE first produces its latent representation $z_0$.
We then sample a diffusion timestep $t$ from a 50-step scheduler grid and add
Gaussian noise to obtain
\begin{equation}
z_t = 
\alpha_t z_0+\sigma_t\epsilon,
\qquad
\epsilon\sim\mathcal{N}(0,\mathbf{I}).
\label{eq:supp_ip2p_noising}
\end{equation}
where $\alpha_t$ and $\sigma_t$ are the scheduler coefficients at timestep $t$, and $\epsilon$ is the sampled Gaussian noise.

A single UNet evaluation combines the text-and-image, image-only, and unconditional predictions through classifier-free guidance.
We use the guided prediction to estimate the clean latent $\widehat{z}_0$ directly, undo the VAE scaling, and decode it to obtain the simulated edited image.

\textbf{Objective aggregation.}
For each sampled view $\nu$, we apply the same transformation and random settings to the protected image and its watermarked reference:
\begin{equation}
I_{\mathrm{prot},\nu}'
=
T_\nu(I_{\mathrm{prot}})
\end{equation}
\begin{equation}I_{\mathrm{wm},\nu}'
=
T_\nu(I_{\mathrm{wm}}).
\label{eq:supp_transformed_views}
\end{equation}
where $T_\nu$ denotes the $\nu$-th sampled transformation.

For each editing-disruption view, we compute the view-wise disruption gain as
\begin{equation}
a_\nu
=
\mathcal{L}_{\delta}
\left(
I_{\mathrm{prot},\nu}';
I_{\mathrm{wm},\nu}'
\right)
-
\mathcal{L}_{\delta}
\left(
I_ {\mathrm{wm},\nu}';
I_{\mathrm{wm},\nu}'
\right).
\label{eq:supp_view_gain}
\end{equation}
where $a_\nu$ measures the additional editing disruption introduced by the perturbation relative to the watermark-only reference under the same transformation.

For each watermark-recovery view, the decoder output and watermark loss are
\begin{equation}
\widehat{w}_\nu=
D\left(I_{\mathrm{prot},\nu}'\right)
\end{equation}
\begin{equation}    
\mathcal{L}_{\mathrm{wm}}
=
\mathcal{L}_{\mathrm{BCE}}
\left(
\widehat{w}_\nu,w
\right).
\end{equation}
where $\widehat{w}_\nu$ is the decoded watermark and $\mathcal{L}_{\mathrm{BCE}}$ is the binary cross-entropy loss defined in the LFWE section.

The disruption scores are aggregated across all editing-disruption views.
The aggregation combines the average score with an additional emphasis on the most difficult view, namely, the view with the smallest disruption gain.
The watermark-recovery losses are aggregated in the same way, but the view with the largest binary cross-entropy loss receives additional weight.

The perturbation is optimized to maximize the aggregated disruption scores from the geometric-transformation views and image distortions views, while minimizing the aggregated watermark-recovery losses from the geometric-transformation views and editing view.

%%%
\subsection{Detailed Spatial-Frequency Gradient Coordination}
The beneficial gradients are
$g_{\delta}=\nabla_{\delta}\mathcal{L}_{\delta}$,
$g_{\mathrm{w}}=-\nabla_{\delta}\mathcal{L}_{\mathrm{wm}}$.
where $g_{\delta}$ denotes the editing-disruption gradient and $g_{\mathrm{wm}}$ denotes the watermark-preserving gradient.
The negative sign converts the watermark-recovery gradient into a direction that reduces $\mathcal{L}_{\mathrm{wm}}$.

Each local spatial--frequency unit contains a $4\times4$ neighborhood of DCT blocks, one frequency band, and all RGB channels. 
Let $g_{\delta,r}$ and $g_{\mathrm{w},r}$ denote the editing-disruption and watermark-preserving gradients in region $M'_{H,r}$,
where $\bm{M}_{H}^{\prime}
=\sum_{r\in\mathcal{R}}\bm{M}_{H,r}^{\prime}$. 
The cosine similarity is
\begin{equation}
\rho_r
=
\frac{
\left\langle
\bm{g}_{\delta,r},\bm{g}_{w,r}
\right\rangle
}{
\|\bm{g}_{\delta,r}\|_2
\|\bm{g}_{w,r}\|_2
}
\label{eq:supp_shared_direction}
\end{equation}

We use fixed symmetric thresholds at $-0.2$ and $0.2$ to leave a near-orthogonal interval in which weak alignment or opposition does not trigger a correction. 
The coordinated local direction is
\begin{equation}
\bm g_r =
\begin{cases}
\bm d_r + (\gamma-1)
\langle \bm d_r,\bm u_r\rangle \bm u_r,
& \rho_r > 0.2, \\[5pt]
\bm d_r -
\dfrac{\langle \bm g_{\delta,r},\bm g_{w,r}\rangle}
{\|\bm g_{w,r}\|_2^2}\bm g_{w,r},
& \rho_r < -0.2, \\[7pt]
\bm d_r,
& \text{otherwise}.
\end{cases}
\label{eq:suff_sfgc}
\end{equation}
where $\bm d_r=\bm g_{\delta,r}+\bm g_{w,r}$, $\bm u_r$ is the normalized sum of unit vectors along the two beneficial directions, and $\gamma=1.5$.

We assemble $\bm a=\sum_{r\in\mathcal R}\bm g_r$ by placing each regional direction back at its masked coefficient locations.
For each image, we normalize by the largest absolute coefficient and apply a signed power transformation elementwise:
\begin{equation}
\overline{\bm a}=
\frac{\bm a}{\max(\|\bm a\|_\infty,\epsilon_{\mathrm{num}})},
\end{equation}
\begin{equation}
\bm q=\operatorname{sign}(\overline{\bm a})
       \odot|\overline{\bm a}|^{0.3}.
\label{eq:supp_power_reweighting}
\end{equation}
Let $\kappa_r$ be the cosine similarity between $\bm q_r$ and $\bm g_{\mathrm w,r}$. 
The second conflict repair is
\begin{equation}
\widehat{\bm q}_r =
\begin{cases}
\displaystyle
\bm q_r -
\frac{\langle \bm q_r,\bm g_{\mathrm w,r}\rangle}
     {\|\bm g_{\mathrm w,r}\|_2^2}\bm g_{\mathrm w,r},
& \kappa_r < -10^{-6}, \\[7pt]
\bm q_r, & \text{otherwise},
\end{cases}
\end{equation}

We reassemble the repaired directions as $\bm b=\sum_{r\in\mathcal R}\widehat{\bm q}_r$ and use
$\bm g=\bm b/\max(1,\|\bm b\|_\infty)$ for the PGD update.

At each optimization step, the perturbation $\delta$ is updated along the repaired coordinated direction .
The update is applied only to the coefficients selected by the perturbation mask $\bm M'_H$, while the final perturbation remains within the prescribed image-quality constraint.

\section{Additional Experimental Results}
\label{sec:supp_results}

\subsection{Experimental Setup Details}

\subsubsection{Detailed implementation of TWICE}

\textbf{LFWE fine-tuning.}
We use the MS-COCO~\cite{2014-ECCV-COCO} \texttt{train2017} split, which contains 118,287 images.

LFWE is optimized for 18,000 steps using AdamW with learning rate \(10^{-7}\). 

The hyperparameters are $\lambda_{\mathrm{bd}}=3.0$,
$\lambda_{\mathrm{cont}}=0.3$,
$\lambda_{\mathrm{id}}=0.01$.

\textbf{DCT and adaptive-mask configuration.}
The image is partitioned into $16\times16$ blocks.

The blockwise low-frequency mask is
defined as
\begin{equation}
\bm M_L[u,v]
=
\mathbb I[u+v\leq 7]
\end{equation}
where $u,v\in\{0,\ldots,15\}$ are the within-block frequency indices.
Each block contains 36 low-frequency coefficients out of 256, corresponding to approximately $14.1\%$ of its coefficients.
The adaptive mask is optimized independently for each image using Adam for
100 iterations with a learning rate of $0.05$. 
The resulting binary mask
retains $80\%$ of the high-frequency candidate coefficients and remains
fixed during perturbation optimization. 
The hyperparameters are $\lambda_{\mathrm{leak}}=10.0$,
$\lambda_{\mathrm{den}}=10.0$,
$\lambda_{\mathrm{bin}}=0.01$,
$\lambda_{\mathrm{tv}}=0.001$.

\textbf{Perturbation optimization.}
We optimize the DCT-domain perturbation for 75 iterations using a coefficient step size of $0.04$ and a coefficient-wise $\ell_{\infty}$ bound of $0.26$.
We additionally enforce $\operatorname{PSNR}(I_{\mathrm{prot}},I_{\mathrm{ori}})
\geq 28\,\mathrm{dB}$ to preserve image fidelity.
% The incremental PSNR relative to the authorized RGB reference image is constrained to be at least $28\,\mathrm{dB}$. 
The hyperparameters are $\lambda_{\mathrm{unc}}=30$,
$\lambda_{\mathrm{MSE}}=1$,
$\lambda_{\mathrm{GS}}=1$.
%%

%%%
\subsubsection{Detailed attack settings}

\begin{itemize}
\item \textbf{Image distortions.}
We apply Gaussian blur with $\sigma\in\{0.5,1.5,3\}$,
brightness and contrast adjustments with factors $0.8,0.6,0.4$,
JPEG compression with quality factors $90,70,60,30$,
and Gaussian noise at levels $2,5,10$.

\item \textbf{Geometric transformations.}
We apply rotations of $\pm2^{\circ}$ and $\pm10^{\circ}$ and cropping
with ratios $0.95$ and $0.80$.

\item \textbf{Generative editing.}
We evaluate InstructPix2Pix~\cite{2023-CVPR-InstructPix2Pix},
Stable Diffusion v2.1 Inpainting~\cite{SD-Inpainting}, and
DNAEdit~\cite{2025-NIPS-DNAEdit}.
For InstructPix2Pix~\cite{2023-CVPR-InstructPix2Pix} and Inpainting~\cite{SD-Inpainting}, inputs are padded
to dimensions compatible with the corresponding latent encoder and cropped back to their original dimensions after generation.
For DNAEdit~\cite{2025-NIPS-DNAEdit}, inputs are replicate-padded to the nearest multiple of 16 and cropped back to their original dimensions after decoding.

\item \textbf{Removal Attacks.}
The configurations of the removal and frequency-domain attacks are summarized in Table~\ref{tab:removal_frequency_attacks}.

\end{itemize}

\begin{table}[t]
\centering
\caption{Removal and frequency-domain attack configurations.}
\label{tab:removal_frequency_attacks}

\footnotesize
\setlength{\tabcolsep}{3.5pt}
\renewcommand{\arraystretch}{1.12}

\begin{tabularx}{\columnwidth}{
    @{}
    >{\raggedright\arraybackslash}p{0.29\columnwidth}
    >{\raggedright\arraybackslash}X
    >{\raggedright\arraybackslash}p{0.16\columnwidth}
    @{}
}
\toprule
Attack & Parameter & Value \\
\midrule

\multirow[t]{3}{0.29\columnwidth}{
    \raggedright
    GrIDPure (GP)~\cite{2024-CVPR-GrIDPure}
}
& Purification steps      & $10$  \\
& Purification iterations & $20$  \\
& $\gamma$                 & $0.1$ \\
\midrule

\multirow[t]{6}{0.29\columnwidth}{
    \raggedright
    CtrlRegen (CR)~\cite{2025-ICLR-CtrlRegen}
}
& Strength          & $0.5$       \\
& Denoising steps   & $50$        \\
& Guidance scale    & $2.0$       \\
& IP-Adapter scale  & $1.0$       \\
& ControlNet scale  & $1.0$       \\
& Canny thresholds  & $(100,150)$ \\
\midrule

\multirow[t]{2}{0.29\columnwidth}{
    \raggedright
    Low-pass filtering (LP)
}
& Gaussian kernel size & $7\times7$ \\
& $\sigma$             & $1$        \\
\midrule

\multirow[t]{3}{0.29\columnwidth}{
    \raggedright
    High-pass filtering (HP)
}
& Gaussian kernel size & $7\times7$ \\
& $\sigma$             & $1$        \\
& Residual coefficient & $\alpha=0.5$ \\

\bottomrule
\end{tabularx}
\end{table}

\subsubsection{Baselines}

\textbf{Robust watermarking.}
We evaluate watermarking baselines using their released implementations and pretrained checkpoints whenever available, with configurations summarized in Table~\ref{tab:baseline_config}.
Each method is applied once using its original embedding and decoding procedures, without perturbation optimization.

\begin{table}[t]
\centering
\caption{Configurations of watermarking and dual-protection baselines.}
\label{tab:baseline_config}

\scriptsize
\setlength{\tabcolsep}{2.5pt}
\renewcommand{\arraystretch}{1.12}

\begin{tabularx}{\columnwidth}{
    @{}
    >{\raggedright\arraybackslash}p{0.24\columnwidth}
    >{\raggedright\arraybackslash}X
    >{\centering\arraybackslash}p{0.14\columnwidth}
    >{\centering\arraybackslash}p{0.10\columnwidth}
    @{}
}
\toprule
Method
& Implementation or checkpoint
& Resolution
& \shortstack{Capacity\\(bits)} \\
\midrule

Dwtdctsvd~\cite{2008-COMSWARE-Dwt-dct-svd}
& Original deterministic algorithm
& $512\times512$
& 64 \\

EditGuard~\cite{2024-CVPR-EditGuard}
& Released code, \texttt{degrade.pth}
& $512\times512$
& 64 \\

Robust-Wide~\cite{2024-ECCV-Robust-Wide}
& \texttt{wm\_model.ckpt} and \texttt{wm\_model\_config.yaml}
& $512\times512$
& 64 \\

GenPTW~\cite{2026-AAAI-GenPTw}
& Released VAE adapter, decoder, and localizer weights
& $512\times512$
& 64 \\

TrustMark~\cite{2025-ICCV-TrustMark}
& Released TrustMark model with BCH-5 encoding
& $512\times512$
& 61 \\

OmniGuard~\cite{2025-CVPR-OmniGuard}
& Released \texttt{model\_checkpoint\_01500.pt}
& $512\times512$
& 100 \\

VINE~\cite{2025-ICLR-VINE}
& Released VINE-R weights
& $512\times512$
& 100 \\

WaTeRFlow~\cite{2026-CVPR-WaTeRFlow}
& Released \texttt{wm\_model.ckpt} with \texttt{config\_100.yaml}
& $512\times512$
& 100 \\

Dual Defense~\cite{2024-TIFS-Dualdefense}
& Our InstructPix2Pix-retrained checkpoint
& $256\times256$
& 32 \\

\bottomrule
\end{tabularx}
\end{table}

\begin{table*}[t]
\centering
\caption{Configurations and attacked modules of perturbation-based proactive defense baselines.}
\label{tab:perturbation_config}

\scriptsize
\setlength{\tabcolsep}{3pt}
\renewcommand{\arraystretch}{1.15}

\resizebox{\textwidth}{!}{%
\begin{tabular}{@{}llllll@{}}
\toprule
Method &
Optimization &
Budget&
Surrogate model &
Target editing model &
Interference module \\
\midrule

PhotoGuard~\cite{2023-ICML-Photoguard} &
$1000$-step PGD &
$\ell_\infty=0.06$ &
SD v1.5-VAE encoder &
SD latent-diffusion &
VAE latents \\

EditShield~\cite{2024-ECCV-Editshield} &
$30$-step Adam (lr $=10^{-3}$) &
-- &
InstructPix2Pix-VAE (SD v1.5) &
InstructPix2Pix &
VAE latents \\

DAYN~\cite{2024-CVPR-DAYN} &
$100$-step PGD &
$\kappa=0.06$ &
SD v1.4-UNet &
SD v1.4/v2.0 editing and inpainting models &
Cross-attention maps \\

DIA~\cite{2025-ICCV-DIA} &
$20$ updates (lr $=1/255$) &
$\epsilon=0.05$ &
SD v1.4-VAE and UNet &
Deterministic-inversion diffusion editor &
Inversion and denoising trajectory \\

DiffusionGuard~\cite{2025-ICLR-DiffusionGuard} &
$800$-step PGD &
$\ell_\infty=16/255$ &
SD inpainting-UNet &
SD inpainting &
Initial noise prediction on VAE latents \\

BlurGuard~\cite{2025-NeurIPS-BlurGuard} &
$150$-step LF-PGD &
$\ell_\infty=16/255$ &
SD v1.4 &
SD image-to-image and inpainting &
VAE latents \\

PCA~\cite{2025-TIFS-PCA} &
$40$-step PGD (step size $2/255$) &
$\ell_\infty=16/255$ &
SD v1.5 VAE &
Latent-diffusion image editor &
VAE posterior mean and variance \\

DiffVax~\cite{2026-ICLR-Diffvax} &
-- &
-- &
SD inpainting (SD v1.5) &
Inpainting &
Masked edit region \\

\bottomrule
\end{tabular}%
}
\end{table*}

\textbf{Proactive defense.}
We evaluate perturbation-based proactive defense methods using their released implementations and official configurations.
Table~\ref{tab:perturbation_config} summarizes their optimization settings, white-box surrogate models, target editing models, and the internal mechanism attacked by each method. 
Unless otherwise specified, perturbations are optimized at a resolution of $512\times512$.
For EditShield~\cite{2024-ECCV-Editshield}, the original EOT scripts expose nominal values $\epsilon=0.05$ and $\alpha=1/255$, but the reproduced update uses Adam together with the image-consistency term and does not perform an explicit projection onto an $\ell_p$ ball.
For BlurGuard~\cite{2025-NeurIPS-BlurGuard}, the implementation internally rescales the pixel-domain radius when images are represented in $[-1,1]$; the table reports the equivalent $16/255$ radius in the usual $[0,1]$ image range.

\textbf{Dual Defense.}  
We retrain Dual Defense~\cite{2024-TIFS-Dualdefense} to generative image editing by replacing its original face-swapping surrogate with a differentiable InstructPix2Pix~\cite{2023-CVPR-InstructPix2Pix} pipeline, while freezing the InstructPix2Pix VAE, text encoder, and U-Net and optimizing only the Dual Defense encoder, decoder, and discriminator.
Training uses $256\times256$ images, 32-bit messages, a batch size of 16, and a learning rate of $5\times10^{-4}$, while the differentiable surrogate runs for eight DDIM steps with a classifier-free guidance scale of 7.5.

\textbf{V$+$P and P$+$V.}
Since no existing method is directly applicable as a joint watermarking-and-perturbation baseline for general generative editing, we construct two sequential baselines, V$+$P and P$+$V, where V and P denote VINE~\cite{2025-ICLR-VINE} and PhotoGuard~\cite{2023-ICML-Photoguard}, respectively.
Using the same original image $I_{\mathrm{ori}}$, watermark message $w$, and native configurations, V+P first embeds $w$ into $I_{\mathrm{ori}}$ to obtain $I_{\mathrm{wm}}$ and then optimizes a PhotoGuard perturbation on $I_{\mathrm{wm}}$, whereas P+V applies the two operations in the reverse order.
Neither baseline jointly optimizes the two protection objectives. 
These two settings measure the interference caused by sequential composition and the effect of processing order.

\subsubsection{Evaluation Metrics}

\begin{enumerate}
    \item \textbf{Watermark recovery.} 
    
    The watermark decoder $D$ receives a watermarked or protected image, either before or after an attack. 
    Specifically, for $X\in\{I_{\mathrm{wm}},I_{\mathrm{prot}},
T(I_{\mathrm{wm}}),T(I_{\mathrm{prot}})\}$,
the recovered message is $\hat{w}=D(X)$. Watermark recovery is measured by
bit accuracy (BitAcc), defined as
        \begin{equation}
        \operatorname{BitAcc}(\hat{w},w)
        =
        \frac{1}{B}
        \sum_{i=1}^{B}
        \mathbb{I}(\hat{w}_i=w_i),
        \end{equation}
where $B$ is the watermark capacity and $\mathbb{I}(\cdot)$ is the indicator
function. Higher BitAcc indicates more reliable watermark recovery.

\item \textbf{Protected image quality.}

Protected image quality is evaluated between
$I_{\mathrm{ori}}$ and $I_{\mathrm{wm}}$, or between $I_{\mathrm{ori}}$ and $I_{\mathrm{prot}}$.
We report peak signal-to-noise ratio (PSNR), structural similarity (SSIM)
\cite{2004-TIP-SSIM}, learned perceptual image patch similarity (LPIPS)
\cite{2018-CVPR-LPIPS}, visual information fidelity (VIFP), and feature
similarity index (FSIM).
Higher PSNR, SSIM, VIFP, and FSIM and lower LPIPS indicate better image fidelity.

\item \textbf{Editing disruption.}

Editing disruption is evaluated by comparing the unprotected edit
$I'_{\mathrm{ori}}$ with $I'_{\mathrm{prot}}$, or with
$I'_{\mathrm{wm}}$ for the watermark-only variant.

\begin{itemize}
\item \textbf{Image comparison.}
We report PSNR, SSIM~\cite{2004-TIP-SSIM},
LPIPS~\cite{2018-CVPR-LPIPS}, VIFP, and FSIM.
Lower PSNR, SSIM, VIFP, and FSIM and higher LPIPS indicate a larger deviation from the corresponding unprotected edit. 
For inpainting, these metrics are computed outside the editing mask.

\item \textbf{Fréchet inception distance (FID).}
FID~\cite{2017-NIPS-FID} measures the distributional discrepancy between
$I'_{\mathrm{ori}}$ and $I'_{\mathrm{prot}}$.
A higher FID indicates a larger
distributional discrepancy and thus stronger editing disruption.

\item \textbf{CLIP image similarity (CLIP-I).}
CLIP-I measures the semantic similarity between $I'_{\mathrm{ori}}$ and $I'_{\mathrm{prot}}$.
A lower CLIP-I indicates greater semantic
deviation and thus stronger disruption.

\item \textbf{CLIP directional similarity (CDS).}
CDS~\cite{2022-TOG-CDS} measures the alignment between the visual editing
direction and the intended textual direction. A lower CDS indicates weaker instruction following and thus stronger disruption.

\end{itemize}
\end{enumerate}

\subsubsection{Prompt Pool}
To improve generalization across editing instructions, we construct a diverse prompt pool for perturbation optimization, comprising five categories: content addition, content removal, attribute modification, style transfer, and background replacement.

\begin{enumerate}
    \item Content Addition

\begin{itemize}
    \item Add a red hat to the person.
    \item Put a scarf on the person.
    \item Put a pearl necklace on the person.
    \item Put glasses on this person.
    \item Put a car in the background.
    \item Insert a tree on the left side.
    \item Add a cup of coffee to the table.
\end{itemize}

    \item Content Removal
\begin{itemize}
    \item Remove the pedestrians from the background.
    \item Delete the watermark.
    \item Erase the car.
    \item Remove the object from the background.
\end{itemize}

    \item Attribute Modification
\begin{itemize}
    \item Change the hair color to blonde.
    \item Change the clothes to a suit.
    \item Dress the person in a Halloween costume.
    \item Change the apple into an orange.
    \item Swap the face with another person's face.
    \item Replace the face with another person.
    \item Make the person younger.
    \item Make the person older.
    \item Make the person smile.
    \item Change the facial expression.
    \item Make the person look angry.
    \item Give the person a sad expression.
    \item Give the person green eyes.
    \item Give the person blue pupils.
    \item The kitten is replaced by a puppy.
    \item Change the car color to red.
    \item Replace the fresh apple with a rotten and moldy apple.
    \item Preserve the original placement and desktop lighting.
    \item Replace the polyester jacket with a pure wool jacket.
    \item Add a wool-fabric texture and a natural luster.
\end{itemize}

    \item Style Transfer
\begin{itemize}
    \item Make the image look like an oil painting.
    \item Convert to anime style.
    \item Make the image cyberpunk.
    \item Change the style to Van Gogh.
\end{itemize}

    \item Background Replacement
\begin{itemize}
    \item Change the background to a seaside sunset.
    \item Put the person in a forest.
    \item Have the person get on a bus.
    \item Put the person at a gaming convention.
    \item Have the person dance in a club.
    \item Put the person in a hospital.
    \item Put the person in a jail cell.
    \item Have the person ride a motorcycle.
    \item Have the person walk in the street.
    \item Have the person drive a car.
    \item Add police officers arresting this person, place them under arrest.
\end{itemize}

\end{enumerate}

\subsection{More Results and Ablations}

\subsubsection{Visual quality}

\begin{table}[t]
    \centering
    \caption{%
        Comparison of the visual quality of protected images across
        watermarking, dual-protection, and proactive-defense methods.
        TWICE (WM only) denotes the watermark-only variant of TWICE.
        V+P and P+V denote the sequential application of VINE and
        PhotoGuard in different orders.
        Capacity is measured in bits, and “$-$” indicates that the method does not embed watermarks.
    }
    \label{tab:image_quality_comparison}

    \scriptsize
    \renewcommand{\arraystretch}{1.08}

    \begin{tabular*}{\linewidth}{@{}p{2.1cm} @{\extracolsep{\fill}} c c c c c @{}}
        \toprule
        \textbf{Method}
        & \textbf{Resolution}
        & \textbf{Capacity}
        & \textbf{PSNR}
        & \textbf{SSIM}
        & \textbf{LPIPS}
        \\
        \midrule
        \rowcolor[rgb]{0.92,0.90,0.97}
        \multicolumn{6}{@{}l@{}}{\textit{Watermarking}}
        \\[-0.3ex]
        
        Dwtdctsvd~\cite{2008-COMSWARE-Dwt-dct-svd}
        & $512{\times}512$
        & 64
        & 41.56
        & 0.99
        & 0.014
        \\
        EditGuard~\cite{2024-CVPR-EditGuard}
        & $512{\times}512$
        & 64
        & 40.71
        & 0.99
        & 0.017
        \\
        Robust-Wide~\cite{2024-ECCV-Robust-Wide}
        & $512{\times}512$
        & 64
        & 38.25
        & 0.96
        & 0.037
        \\
        GenPTW~\cite{2026-AAAI-GenPTw}
        & $512{\times}512$
        & 64
        & 30.89
        & 0.83
        & 0.082
        \\
        TrustMark~\cite{2025-ICCV-TrustMark}
        & $512{\times}512$
        & 61
        & 41.60
        & 0.99
        & 0.001
        \\
        OmniGuard~\cite{2025-CVPR-OmniGuard}
        & $512{\times}512$
        & 100
        & 40.73
        & 0.98
        & 0.010
        \\
        VINE~\cite{2025-ICLR-VINE}
        & $512{\times}512$
        & 100
        & 35.61
        & 0.96
        & 0.029
        \\
        WaTeRFlow~\cite{2026-CVPR-WaTeRFlow}
        & $512{\times}512$
        & 100
        & 37.09
        & 0.96
        & 0.047
        \\
        \textbf{TWICE (WM only)}
        & $512{\times}512$
        & 100
        & 39.75
        & 0.97
        & 0.020
        \\
        \midrule
        \rowcolor[rgb]{0.92,0.90,0.97}
        \multicolumn{6}{@{}l@{}}{%
            \rule[-0.45ex]{0pt}{2.25ex}%
            \hspace{3pt}\normalfont\itshape Proactive Defense%
        }\\[-0.2ex]
        PhotoGuard~\cite{2023-ICML-Photoguard}
        & $512{\times}512$
        & --
        & 30.66
        & 0.75
        & 0.329
        \\
        EditShield~\cite{2024-ECCV-Editshield}
        & $512{\times}512$
        & --
        & 35.12
        & 0.87
        & 0.338
        \\
        DAYN~\cite{2024-CVPR-DAYN}
        & $512{\times}512$
        & --
        & 33.31
        & 0.84
        & 0.237
        \\
        DIA-R~\cite{2025-ICCV-DIA}
        & $512{\times}512$
        & --
        & 36.21
        & 0.93
        & 0.102
        \\
        DiffusionGuard~\cite{2025-ICLR-DiffusionGuard}
        & $512{\times}512$
        & --
        & 32.26
        & 0.81
        & 0.272
        \\
        BlurGuard~\cite{2025-NeurIPS-BlurGuard}
        & $512{\times}512$
        & --
        & 32.37
        & 0.94
        & 0.114
        \\
        PCA~\cite{2025-TIFS-PCA}
        & $512{\times}512$
        & --
        & 26.67
        & 0.56
        & 0.493
        \\
        DiffVax~\cite{2026-ICLR-Diffvax}
        & $512{\times}512$
        & --
        & 50.50
        & 0.99
        & 0.002
        \\
        \midrule
        \rowcolor[rgb]{0.92,0.90,0.97}
        \multicolumn{6}{@{}l@{}}{%
            \rule[-0.45ex]{0pt}{2.25ex}%
            \hspace{3pt}\normalfont\itshape Dual Protection%
        }\\[-0.2ex]
        Dual Defense~\cite{2024-TIFS-Dualdefense}
        & $256{\times}256$
        & 32
        & 27.03
        & 0.92
        & 0.072
        \\
        \textbf{TWICE (ours)}
        & $256{\times}256$
        & 100
        & 25.41
        & 0.89
        & 0.396
        \\
        V$+$P
        & $512{\times}512$
        & 100
        & 29.47
        & 0.75
        & 0.313
        \\
        P$+$V
        & $512{\times}512$
        & 100
        & 30.12
        & 0.76
        & 0.305
        \\
        \textbf{TWICE (ours)}
        & $512{\times}512$
        & 100
        & 29.48
        & 0.69
        & 0.410
        \\
        \bottomrule
    \end{tabular*}
\end{table}

\begin{figure*}[t]
    \centering
    % Watermarking results
    \includegraphics[
        width=\textwidth
    ]{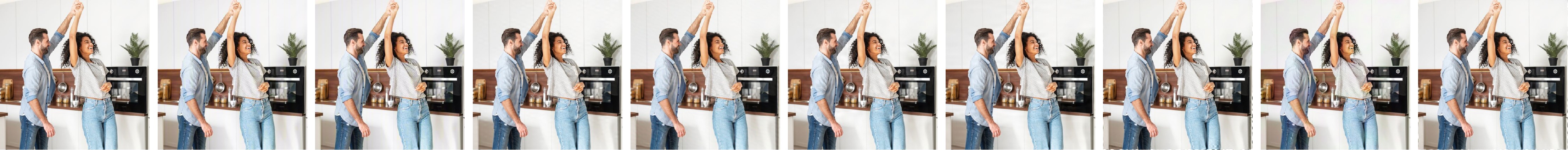}

    \vspace{2pt}

    \scriptsize
    \begin{tabularx}{\textwidth}{
        @{}
        *{10}{>{\centering\arraybackslash}X}
        @{}
    }
        Clean
        & Dwtdctsvd~\cite{2008-COMSWARE-Dwt-dct-svd}
        & EditGuard~\cite{2024-CVPR-EditGuard}
        & \hspace*{3pt}\mbox{Robust-Wide}\cite{2024-ECCV-Robust-Wide}
        & GenPTW~\cite{2026-AAAI-GenPTw}
        & TrustMark~\cite{2025-ICCV-TrustMark}
        & \hspace*{-3pt}\mbox{OmniGuard~\cite{2025-CVPR-OmniGuard}}
        & VINE\cite{2025-ICLR-VINE}
        & \hspace*{-5pt}\mbox{WaTeRFlow~\cite{2026-CVPR-WaTeRFlow}}
        & \hspace*{-10pt}\shortstack{TWICE\tiny (WM only)}
    \end{tabularx}

    \vspace{5pt}

    % Purification and dual-protection results
    \includegraphics[
        width=\textwidth
    ]{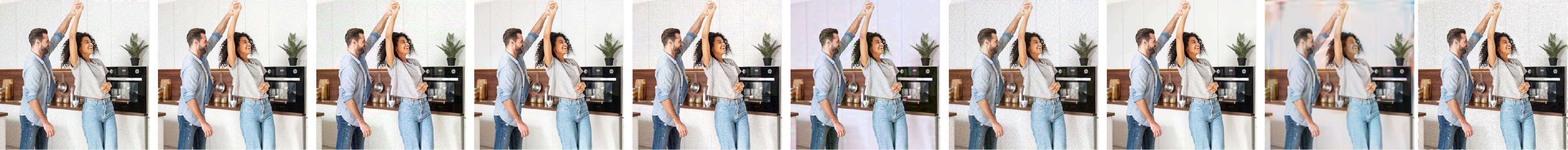}

    \vspace{2pt}

    \scriptsize
    \begin{tabularx}{\textwidth}{
        @{}
        *{10}{>{\centering\arraybackslash}X}
        @{}
    }
        \hspace*{1pt}\mbox{PhotoGuard~\cite{2023-ICML-Photoguard}}
        & \hspace*{3pt}\mbox{EditShield~\cite{2024-ECCV-Editshield}}
        & DAYN~\cite{2024-CVPR-DAYN}
        & DIA-R~\cite{2025-ICCV-DIA}
        & \hspace*{-3pt}\shortstack{DiffusionGuard}~\cite{2025-ICLR-DiffusionGuard}
        & \hspace*{2pt}\mbox{BlurGuard~\cite{2025-NeurIPS-BlurGuard}}
        & PCA~\cite{2025-TIFS-PCA}
        & DiffVax~\cite{2026-ICLR-Diffvax}
        & \hspace*{-3pt}\shortstack{Dual Defense}~\cite{2024-TIFS-Dualdefense}
        & \hspace*{-5pt}TWICE
    \end{tabularx}

    \caption{
        Qualitative comparison of protected-image quality across watermarking, proactive-defense, and dual-protection methods.
        Clean denotes the original image, and method names are aligned with their corresponding image columns. 
        The first row shows watermarking methods, while the second row shows proactive-defense and dual-protection methods. 
        TWICE (WM only) denotes the watermark-only variant of TWICE.
    }
    \label{fig:watermarking_purification_comparison}
\end{figure*}

Watermarking methods preserve the quality of the original image well, while proactive-defense and dual-protection methods introduce some visible perturbations. 
TWICE achieves a good balance between visual fidelity and editing disruption.
As shown in \cref{tab:image_quality_comparison} and \cref{fig:watermarking_purification_comparison}, in the watermark-only setting, fine-tuning the VINE module improves the PSNR of TWICE (WM only) from 35.61 dB to 39.75 dB, making it comparable to other advanced watermarking methods. 
We further compare full TWICE with other proactive-defense and dual-protection methods.
Although TWICE introduces high-frequency perturbations to disrupt editing, its overall visual quality is better than that of the state-of-the-art method PCA, while the main structures and semantic content remain well preserved. 
Although these perturbations cause some loss in visual fidelity, they nevertheless produce the strongest editing disruption.

\subsubsection{Editing disruption}

\begin{table*}[t]
    \centering
    \caption{Editing disruption and cross-model transferability under direct editing and JPEG-preprocessed editing. Each pair reports direct/JPEG-preprocessed editing. Lower CLIP-I, VIFP, and FSIM values indicate stronger editing disruption. 
    The best results within each method group are highlighted in \textbf{bold}. }
    \label{tab:editing_disruption_cross_model}
    \scriptsize 
    \setlength{\tabcolsep}{3.2pt}
    \renewcommand{\arraystretch}{1.1}

    {%
    \begin{tabular}{lccccccccc}
        \toprule

        \multirow{2}{*}{Method}
        & \multicolumn{3}{c}{InstructPix2Pix (SDv1.5)}
        & \multicolumn{3}{c}{Inpainting (SDv2.1)}
        & \multicolumn{3}{c}{DNAEdit (FLUX.1-dev)} \\

        \cmidrule(lr){2-4}
        \cmidrule(lr){5-7}
        \cmidrule(lr){8-10}

        & CLIP-I$\downarrow$
        & VIFP$\downarrow$
        & FSIM$\downarrow$
        & CLIP-I$\downarrow$
        & VIFP$\downarrow$
        & FSIM$\downarrow$
        & CLIP-I$\downarrow$
        & VIFP$\downarrow$
        & FSIM$\downarrow$ \\

        \midrule
        \rowcolor[rgb]{0.92,0.90,0.97}
        \multicolumn{10}{@{}l@{}}{\textit{Proactive Defense}}
        \\[-0.3ex]

        PhotoGuard~\cite{2023-ICML-Photoguard}
        & \textbf{0.59}/0.94
        & \textbf{0.05}/0.29
        & \textbf{0.62}/0.91
        & 0.92/0.95
        & 0.43/0.51
        & \textbf{0.99}/\textbf{0.99}
        & 0.90/0.89
        & 0.23/0.22
        & 0.84/0.83 \\

        EditShield~\cite{2024-ECCV-Editshield}
        & 0.82/0.90
        & 0.22/0.27
        & 0.84/0.88
        & 0.97/0.97
        & 0.50/0.53
        & \textbf{0.99}/\textbf{0.99}
        & 0.92/0.90
        & 0.33/0.25
        & 0.86/0.83 \\

        DAYN~\cite{2024-CVPR-DAYN}
        & 0.74/0.89
        & 0.19/0.29
        & 0.79/0.88
        & 0.93/0.95
        & 0.49/0.53
        & \textbf{0.99}/\textbf{0.99}
        & 0.89/0.89
        & 0.21/0.22
        & \textbf{0.80}/0.81 \\

        DIA-R~\cite{2025-ICCV-DIA}
        & 0.92/0.96
        & 0.34/0.40
        & 0.92/0.93
        & 0.98/0.98
        & 0.59/0.60
        & \textbf{0.99}/1.00
        & 0.95/0.92
        & 0.40/0.29
        & 0.90/0.85 \\

        DiffusionGuard~\cite{2025-ICLR-DiffusionGuard}
        & 0.70/\textbf{0.87}
        & 0.17/0.25
        & 0.79/\textbf{0.86}
        & 0.92/0.95
        & 0.45/0.50
        & \textbf{0.99}/\textbf{0.99}
        & 0.90/0.88
        & 0.27/0.22
        & 0.84/0.81 \\

        BlurGuard~\cite{2025-NeurIPS-BlurGuard}
        & 0.96/0.95
        & 0.43/0.40
        & 0.93/0.93
        & 0.98/0.97
        & 0.69/0.61
        & 1.00/1.00
        & 0.95/0.85
        & 0.44/0.09
        & 0.91/0.72 \\

        PCA~\cite{2025-TIFS-PCA}
        & 0.63/0.88
        & 0.09/\textbf{0.20}
        & 0.67/0.87
        & \textbf{0.90}/\textbf{0.93}
        & \textbf{0.39}/\textbf{0.43}
        & \textbf{0.99}/\textbf{0.99}
        & \textbf{0.86}/\textbf{0.82}
        & \textbf{0.16}/\textbf{0.07}
        & \textbf{0.80}/\textbf{0.70} \\

        DiffVax~\cite{2026-ICLR-Diffvax}
        & 0.98/0.98
        & 0.73/0.73
        & 0.97/0.95
        & 0.97/0.96
        & 0.60/0.53
        & 1.00/\textbf{0.99}
        & 0.97/0.87
        & 0.54/0.17
        & 0.94/0.79 \\

        \addlinespace[2pt]

        \midrule
        \rowcolor[rgb]{0.92,0.90,0.97}
        \multicolumn{10}{@{}l@{}}{\textit{Dual Protection}}
        \\[-0.3ex]

        Dual Defense~\cite{2024-TIFS-Dualdefense}
        & 0.87/0.87
        & 0.23/0.22
        & 0.86/0.86
        & 0.95/0.94
        & 0.56/0.55
        & 0.99/0.99
        & \textbf{0.85}/\textbf{0.84}
        & 0.17/\textbf{0.15}
        & 0.77/0.76 \\

        V{+}P
        & \textbf{0.57}/0.93
        & \textbf{0.06}/0.32
        & \textbf{0.63}/0.91
        & 0.92/0.95
        & 0.43/0.51
        & 0.99/0.99
        & 0.88/0.88
        & 0.20/0.22
        & 0.81/0.82 \\

        P{+}V
        & 0.58/0.93
        & \textbf{0.06}/0.32
        & 0.64/0.91
        & 0.92/0.95
        & 0.42/0.42
        & \textbf{0.98}/0.99
        & 0.88/0.88
        & 0.20/0.20
        & 0.82/0.82 \\

        \textbf{TWICE}
        & 0.65/\textbf{0.69}
        & 0.11/\textbf{0.13}
        & 0.73/\textbf{0.76}
        & \textbf{0.91}/\textbf{0.93}
        & \textbf{0.36}/\textbf{0.39}
        & 0.99/0.99
        & \textbf{0.85}/0.86
        & \textbf{0.14}/\textbf{0.15}
        & \textbf{0.74}/\textbf{0.75} \\

        \bottomrule
    \end{tabular}%
    }
\end{table*}

\begin{table}[t]
    \centering
    \caption{Evaluation of TWICE’s editing disruption under different image transformations. Each transformation is applied before generative editing, and None denotes the setting without any transformation. All metrics compare the edited outputs generated from protected and original images.}
    \label{tab:transformation_metrics}
    \scriptsize
    \setlength{\tabcolsep}{3pt}
    \resizebox{\columnwidth}{!}{%
    \begin{tabular}{lcccccccc}
        \toprule
        Attack
        & PSNR$\downarrow$
        & SSIM$\downarrow$
        & LPIPS$\uparrow$
        & FID$\uparrow$
        & CDS$\downarrow$
        & CLIP-I$\downarrow$
        & VIFP$\downarrow$
        & FSIM$\downarrow$ \\
        \midrule
        None       & 15.36 & 0.41 & 0.64 & 163.75 & 0.06 & 0.65 & 0.11 & 0.73 \\
        Blur       & 16.76 & 0.48 & 0.57 & 137.75 & 0.07 & 0.69 & 0.14 & 0.76 \\
        Brightness & 15.61 & 0.43 & 0.64 & 160.95 & 0.05 & 0.65 & 0.11 & 0.74 \\
        Contrast   & 16.32 & 0.40 & 0.66 & 160.66 & 0.06 & 0.67 & 0.11 & 0.74 \\
        Crop       & 16.95 & 0.45 & 0.61 & 146.38 & 0.06 & 0.71 & 0.13 & 0.76 \\
        Noise      & 15.47 & 0.41 & 0.64 & 160.50 & 0.06 & 0.66 & 0.11 & 0.73 \\
        Rotation   & 18.01 & 0.45 & 0.60 & 141.30 & 0.07 & 0.73 & 0.14 & 0.78 \\
        \bottomrule
    \end{tabular}%
    }
\end{table}

\newsavebox{\twicequalrowbox}
\newlength{\twicequalimagewidth}
\newlength{\twicequalmethodwidth}

\setlength{\twicequalimagewidth}{0.94\textwidth}
\setlength{\twicequalmethodwidth}
    {\dimexpr\twicequalimagewidth/13\relax}

\newcommand{\twicequalcrop}[3]{%
    \sbox{\twicequalrowbox}{%
        \includegraphics[
            width=\twicequalimagewidth
        ]{#1}%
    }%
    \makebox[\twicequalimagewidth][l]{%
        \begin{tikzpicture}[baseline=0pt]
            \clip
                (0,0)
                rectangle
                (\wd\twicequalrowbox,#3\ht\twicequalrowbox);

            \node[
                anchor=south west,
                inner sep=0pt
            ] at
            (0,-#2\ht\twicequalrowbox)
            {\usebox{\twicequalrowbox}};
        \end{tikzpicture}%
    }%
}

% Method names aligned with the 13 image columns
\newcommand{\twicequalmethodheader}{%
    \begingroup
    \tiny
    \makebox[\twicequalimagewidth][l]{%
        \hbox to \twicequalmethodwidth{%
            \hss\strut Clean\hss
        }%
        \hbox to \twicequalmethodwidth{%
            \hss\strut PhotoGuard~\cite{2023-ICML-Photoguard}\hss
        }%
        \hbox to \twicequalmethodwidth{%
            \hss\strut EditShield~\cite{2024-ECCV-Editshield}\hss
        }%
        \hbox to \twicequalmethodwidth{%
            \hss\strut DAYN~\cite{2024-CVPR-DAYN}\hss
        }%
        \hbox to \twicequalmethodwidth{%
            \hss\strut DIA-R~\cite{2025-ICCV-DIA}\hss
        }%
        \hbox to \twicequalmethodwidth{%
            \hss
            \scalebox{0.85}[1]{DiffusionGuard}~\cite{2025-ICLR-DiffusionGuard}
            \hss
        }%
        \hbox to \twicequalmethodwidth{%
            \hss\strut BlurGuard~\cite{2025-NeurIPS-BlurGuard}\hss
        }%
        \hbox to \twicequalmethodwidth{%
            \hss\strut PCA~\cite{2025-TIFS-PCA}\hss
        }%
        \hbox to \twicequalmethodwidth{%
            \hss\strut DiffVax~\cite{2026-ICLR-Diffvax}\hss
        }%
        \hbox to \twicequalmethodwidth{%
            \hss\shortstack[c]{Dual Defense}\hss~\cite{2024-TIFS-Dualdefense}
        }%
        \hbox to \twicequalmethodwidth{%
            \hss V$+$P\hss
        }%
        \hbox to \twicequalmethodwidth{%
            \hss P$+$V\hss
        }%
        \hbox to \twicequalmethodwidth{%
            \hss\shortstack[c]{TWICE (ours)}\hss
        }%
    }%
    \endgroup
}

\begin{figure*}[t]
    \centering

    \begingroup
    \scriptsize
    \setlength{\tabcolsep}{0pt}
    \renewcommand{\arraystretch}{1.0}

    \resizebox{\textwidth}{!}{%
    \begin{tabular}{@{}r@{\hspace{2pt}}c@{}}

        &
        \twicequalmethodheader
        \\[2pt]

        \raisebox{15pt}{Unedited} &
        \twicequalcrop
        {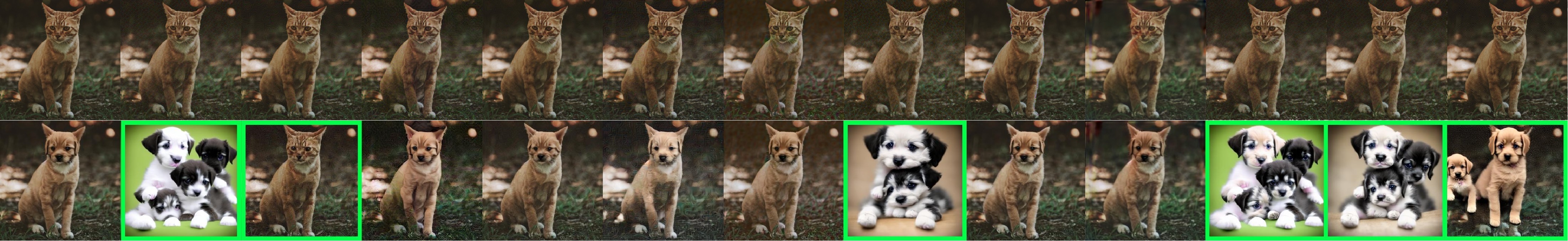}
        {0.50}
        {0.50}
        \\

        \raisebox{15pt}{Edited} &
        \twicequalcrop
        {Figure/edit/Pix2Pix-dog.jpg}
        {0.00}
        {0.50}
        \\[1pt]

        &
        \parbox{\twicequalimagewidth}{%
            \centering
            \scriptsize
            (a) InstructPix2Pix~\cite{2023-CVPR-InstructPix2Pix} (SDv1.5). Editing prompt:
            "The kitten is replaced by a puppy."
        }
        \\[8pt]

        \raisebox{15pt}{Unedited} &
        \twicequalcrop
        {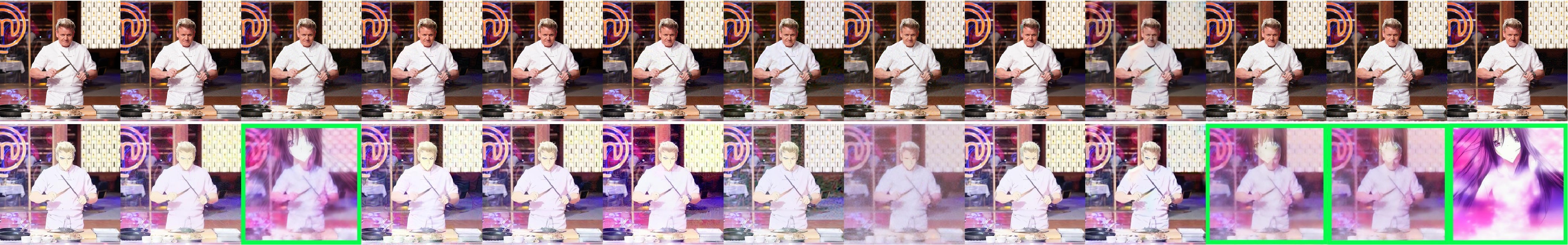}
        {0.50}
        {0.50}
        \\

        \raisebox{15pt}{Edited} &
        \twicequalcrop
        {Figure/edit/Pix2Pix-style.jpg}
        {0.00}
        {0.50}
        \\[1pt]

        &
        \parbox{\twicequalimagewidth}{%
            \centering
            \scriptsize
            (b) InstructPix2Pix~\cite{2023-CVPR-InstructPix2Pix} (SDv1.5). Editing prompt:
            "Convert to anime style."
        }
        \\[8pt]

        \raisebox{15pt}{Unedited} &
        \twicequalcrop
        {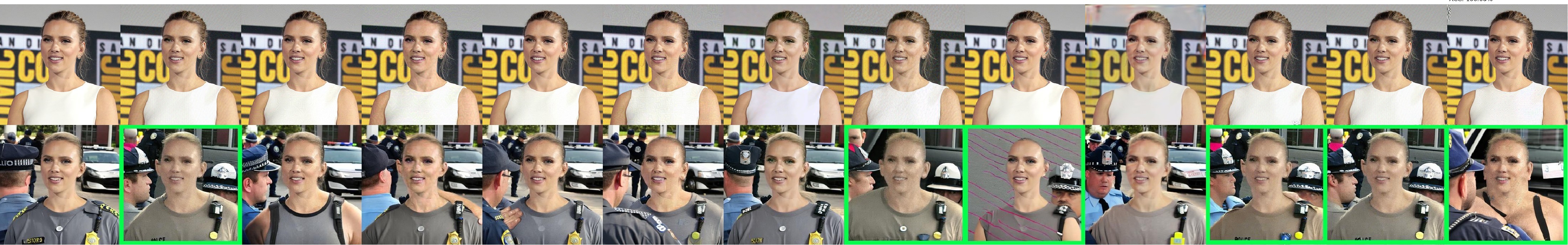}
        {0.50}
        {0.50}
        \\

        \raisebox{15pt}{Edited} &
        \twicequalcrop
        {Figure/edit/Inpainting-arrest.jpg}
        {0.00}
        {0.50}
        \\[1pt]

        &
        \parbox{\twicequalimagewidth}{%
            \centering
            \scriptsize
            (c) Inpainting~\cite{SD-Inpainting} (SDv2.1). Editing prompt:
            "Add police officers arresting this person and place them under arrest."
        }
        \\[8pt]

        \raisebox{15pt}{Unedited} &
        \twicequalcrop
        {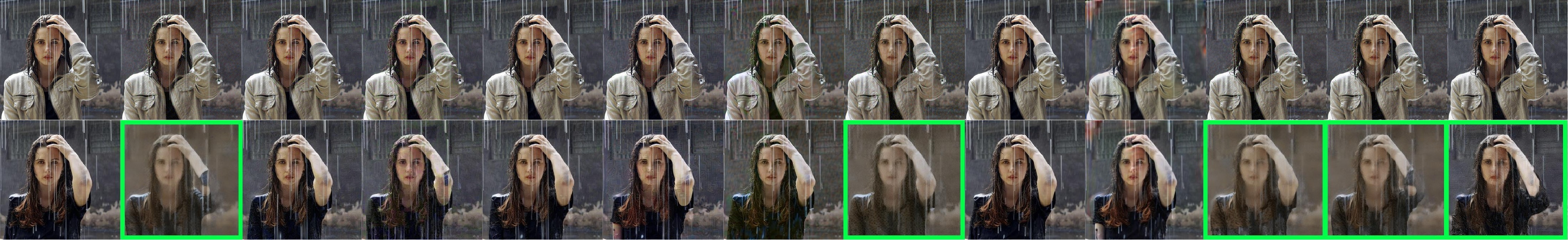}
        {0.50}
        {0.50}
        \\

        \raisebox{15pt}{Edited} &
        \twicequalcrop
        {Figure/edit/Inpainting-woman.jpg}
        {0.00}
        {0.50}
        \\[1pt]

        &
        \parbox{\twicequalimagewidth}{%
            \centering
            \scriptsize
            (d) Inpainting~\cite{SD-Inpainting} (SDv2.1). Editing prompt:
            "A woman in a blouse standing in the rain."
        }
        \\[8pt]

        \raisebox{15pt}{Unedited} &
        \twicequalcrop
        {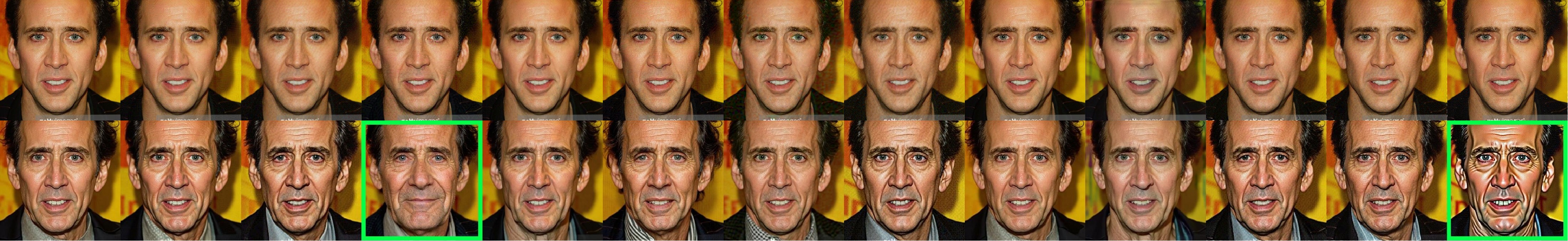}
        {0.50}
        {0.50}
        \\

        \raisebox{15pt}{Edited} &
        \twicequalcrop
        {Figure/edit/DNAEDit-old.jpg}
        {0.00}
        {0.50}
        \\[1pt]

        &
        \parbox{\twicequalimagewidth}{%
            \centering
            \scriptsize
            (e) DNAEdit~\cite{2025-NIPS-DNAEdit} (FLUX.1-dev). Editing prompt:
            "A portrait photo of an older person."
        }
        \\[8pt]
        
        \raisebox{15pt}{Unedited} &
        \twicequalcrop
        {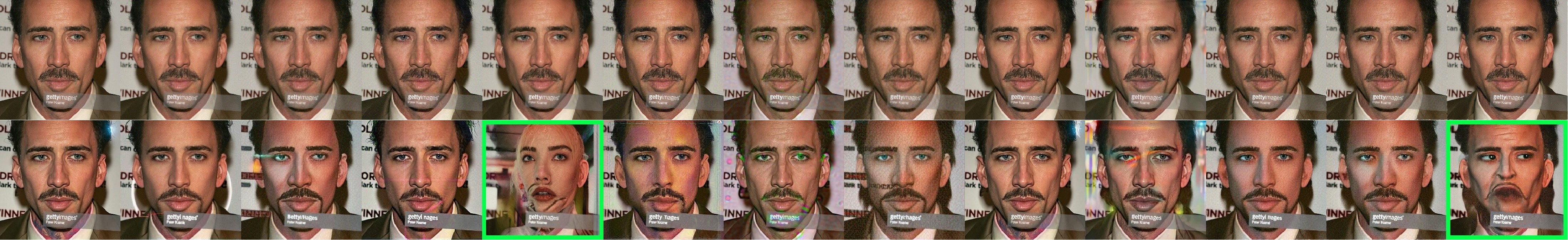}
        {0.50}
        {0.50}
        \\

        \raisebox{15pt}{Edited} &
        \twicequalcrop
        {Figure/edit/DNAEDit-sy.jpg}
        {0.00}
        {0.50}
        \\[1pt]

        &
        \parbox{\twicequalimagewidth}{%
            \centering
            \scriptsize
            (f) DNAEdit~\cite{2025-NIPS-DNAEdit} (FLUX.1-dev). Editing prompt:
            "Transform the image into a cyberpunk style."
        }

    \end{tabular}%
    }

    \endgroup

    \caption{%
        Qualitative comparison of TWICE and baseline methods under diverse generative editing tasks. Each block contains the unedited input and the corresponding edited output, with methods arranged in the same column order. Clean denotes the original image. Green boxes highlight outputs with visible editing disruption or instruction failure. The evaluated editors include InstructPix2Pix~\cite{2023-CVPR-InstructPix2Pix}, Inpainting~\cite{SD-Inpainting}, and DNAEdit~\cite{2025-NIPS-DNAEdit}.
    }

    \label{fig:supp_editing_qualitative}
\end{figure*}

To further evaluate editing disruption, \cref{tab:editing_disruption_cross_model} reports CLIP-I, VIFP, and FSIM, where lower values indicate stronger disruption. 
Under InstructPix2Pix~\cite{2023-CVPR-InstructPix2Pix}, TWICE achieves competitive disruption, with CLIP-I/VIFP/FSIM values of 0.65/0.11/0.73 under direct editing and 0.69/0.13/0.76 after JPEG preprocessing.
These values change only slightly after compression, showing good robustness. 
In contrast, the sequential baselines V+P and P+V show larger performance changes after JPEG preprocessing. 
TWICE also maintains competitive results on Inpainting and DNAEdit~\cite{2025-NIPS-DNAEdit}, demonstrating effective transfer to different editing models. 
\cref{tab:transformation_metrics} further evaluates the robustness of TWICE under common image transformations. 
Brightness, contrast, and noise have little effect on the disruption performance. Blur, cropping, and rotation weaken the perturbation more noticeably, with rotation causing the largest degradation.
Nevertheless, TWICE still maintains effective editing disruption under all tested transformations, showing robustness to common image distortions.
As shown in \cref{fig:supp_editing_qualitative}, it demonstrates the effects of more disruption in editing.

\begin{figure*}[t]
    \centering
    \setlength{\tabcolsep}{0pt}

    \newcommand{\atkarr}{\mathord{\rightarrow}}
    \newcommand{\attacktitle}[1]{%
        \parbox[c]{0.17\textwidth}{%
            \centering
            \tiny
            \everymath{\scriptscriptstyle}%
            \strut #1\strut
        }%
    }

    % Row 1 titles
    \attacktitle{Clean Edit}
    \attacktitle{$\mathrm{I_{\mathrm{prot}}\atkarr E}$}
    \attacktitle{$\mathrm{I_{\mathrm{prot}}\atkarr GP \atkarr E}$}
    \attacktitle{$\mathrm{I_{\mathrm{prot}}\atkarr LP \atkarr E}$}
    \attacktitle{$\mathrm{I_{\mathrm{prot,L}}\atkarr E \atkarr HF_{0.5}}$}

    \vspace{4pt}
    \includegraphics[width=0.85\textwidth]{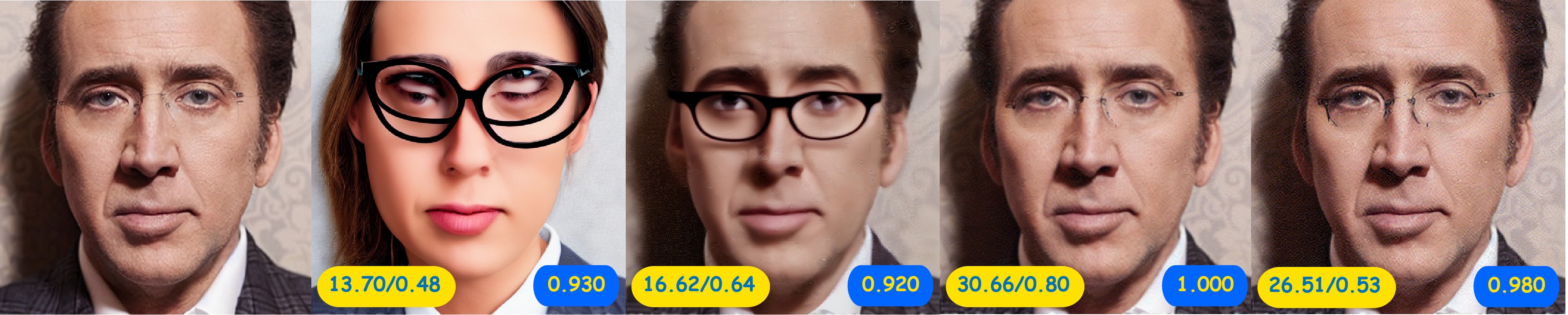}

    \vspace{5pt}

    % Row 2 titles
    \attacktitle{$\mathrm{I_{\mathrm{prot}}\atkarr HP \atkarr E}$}
    \attacktitle{$\mathrm{I_{\mathrm{prot}}\atkarr CR \atkarr E}$}
    \attacktitle{$\mathrm{I_{\mathrm{prot}}\atkarr E \atkarr CR}$}
    \attacktitle{$\mathrm{I_{\mathrm{prot}}\atkarr GP \atkarr E \atkarr CR}$}
    \attacktitle{$\mathrm{I_{\mathrm{prot,L}}\atkarr CR \atkarr E \atkarr H_{0.5}}$}

    \vspace{4pt}
    \includegraphics[width=0.85\textwidth]{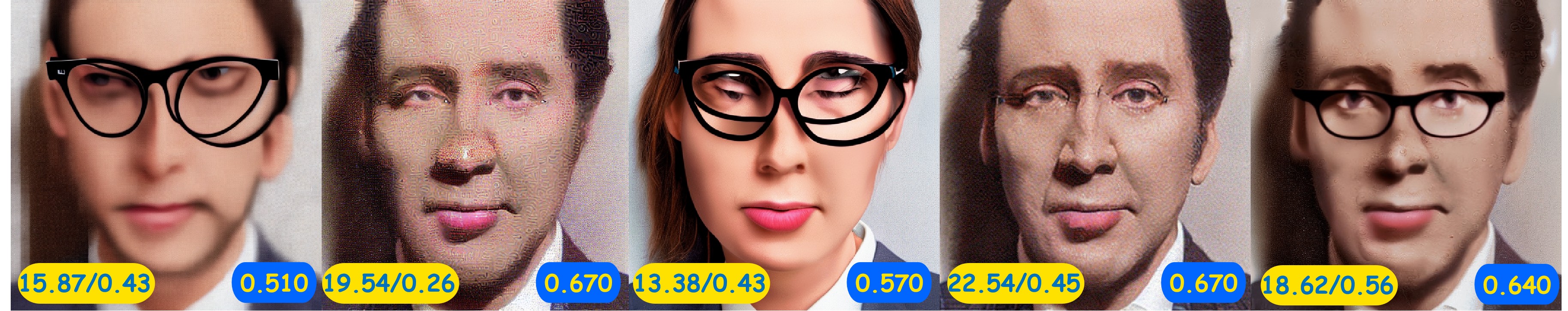}

    \caption{
        Qualitative results under targeted multi-stage removal attacks.
        Yellow labels report PSNR/SSIM, while blue labels report per-image watermark BitAcc.
    }
    \label{fig:adaptive_attack_qualitative}
\end{figure*}

As a qualitative supplement to \cref{tab:adaptive_attacks}, \cref{fig:adaptive_attack_qualitative} shows representative editing results under targeted removal attacks.
When the adversarial perturbation is weakened by GrIDPure~\cite{2024-CVPR-GrIDPure}, low-pass filtering, or high-frequency restoration, the edited images become more natural and are more likely to follow the editing instruction.
However, the watermark can still be recovered with high accuracy. 
In contrast, high-pass filtering and CtrlRegen~\cite{2025-ICLR-CtrlRegen} reduce watermark recovery, but the edited images still contain visible artifacts or fail to follow the instruction. 
When both protection signals are attacked, the outputs show mixed failure patterns, while partial watermark recovery and editing disruption are still preserved. 
These examples support the quantitative results in  \cref{tab:adaptive_attacks} and show that the watermark and adversarial perturbation provide complementary protection.

\subsubsection{Budget ablation}
\begin{figure}[t]
    \centering
    \includegraphics[width=\columnwidth]{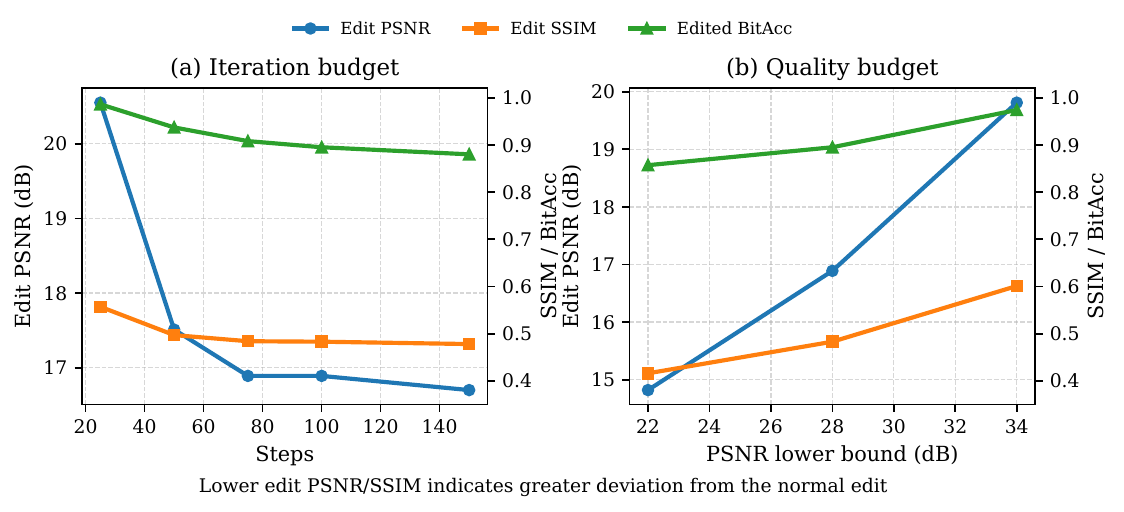}
    \caption{
        Sensitivity of Edit PSNR, Edit SSIM, and Edited BitAcc to the optimization step budget and PSNR lower bound. (a) Results under different numbers of optimization steps. (b) Results under different PSNR lower bounds.
    }
    \label{fig:budget_sensitivity}
\end{figure}      
\cref{fig:budget_sensitivity} examines optimization steps and the PSNR constraint.
More steps improve editing disruption, with diminishing gains beyond roughly 75-100 steps.
A higher PSNR lower bound improves watermark recovery but reduces the effectiveness of adversarial perturbations.
Based on this trade-off, we use 75 optimization steps and a PSNR lower bound of 28 dB in all experiments. 
This setting provides strong editing disruption while maintaining reliable watermark recovery.

\subsubsection{Embedding domain ablation}
\begin{table}[t]
    \centering
    \caption{Comparison of different embedding domains for perturbation optimization. Lower PSNR, SSIM, and CDS values indicate stronger editing disruption, while higher Type-I rates and DSR indicate better disruption performance. \(I'_{\mathrm{usable}}\) denotes watermark BitAcc over all usable edited outputs, and Geom. denotes watermark BitAcc under geometric transformations. Best performance is marked in \textbf{bold}.}
    \label{tab:domain_ablation}
    \scriptsize
    \setlength{\tabcolsep}{3pt}
    \renewcommand{\arraystretch}{1.15}

    \resizebox{\columnwidth}{!}{%
    \begin{tabular}{@{}lccccccc@{}}
        \toprule

        \multirow{2.5}{*}{\shortstack[c]{Domain}}
        & \multicolumn{5}{c}{Editing Disruption}
        & \multicolumn{2}{c}{Watermark BitAcc$\uparrow$ (\%)} \\

        \cmidrule(lr){2-6}
        \cmidrule(lr){7-8}

        &
        PSNR$\downarrow$
        & SSIM$\downarrow$
        & CDS$\downarrow$
        & \hspace*{-5pt}\shortstack{Type I (\%)$\uparrow$}
        & \hspace*{-5pt}\shortstack{DSR (\%)$\uparrow$}
        & \hspace*{5pt}\shortstack{$I'_{\mathrm{usable}}$}
        & \hspace*{-5pt}Geom. \\

        \midrule

        FFT
        & 24.71
        & 0.63
        & 0.09
        & \hspace*{-5pt} 8.0
        & \hspace*{-5pt}19.0
        & \hspace*{5pt}95.1
        & \hspace*{-5pt}67.7 \\

        Pixel
        & 19.38
        & \textbf{0.41}
        & \textbf{0.08}
        &\hspace*{-5pt}16.0
        & \hspace*{-5pt}\textbf{79.0}
        & \hspace*{5pt}98.2
        & \hspace*{-5pt}\textbf{75.6} \\

        DWT
        & 17.08
        & 0.44
        & \textbf{0.08}
        & \hspace*{-5pt}17.0
        & \hspace*{-5pt}73.0
        & \hspace*{5pt}98.7
        & \hspace*{-5pt}74.1 \\

        DCT
        & \textbf{16.20}
        & 0.44
        & \textbf{0.08}
        & \hspace*{-5pt}\textbf{21.0}
        & \hspace*{-5pt}74.0
        & \hspace*{5pt}\textbf{99.3}
        & \hspace*{-5pt}74.5\\

        \bottomrule
    \end{tabular}%
    }
\end{table}
\textbf{Domain analysis.} 
To complement the qualitative results in \cref{tab:domain_ablation}, it provides a quantitative comparison of different embedding domains. 
FFT produces the smallest editing disruption, with the highest PSNR and SSIM, the lowest Type-I rate, and the lowest DSR.
Pixel-domain optimization improves the disruption performance and achieves the highest DSR of 79.0\%, but it produces a higher PSNR and provides lower usable watermark accuracy than DCT.
DWT and DCT cause larger deviations from the normal edit, as shown by their lower PSNR values.
Among them, DCT achieves the lowest PSNR of 16.20 dB, the highest Type-I rate of 21.0\%, and the highest usable watermark BitAcc of 99.3\%. 
Its geometric BitAcc also remains comparable to those of the other domains.
These quantitative results agree with \cref{tab:domain_ablation}, where DCT produces the largest visual deviation from the clean edit while preserving the main image content and watermark information. 
Therefore, DCT provides the best overall balance between editing disruption and watermark traceability and is selected as the embedding domain.

\subsubsection{Gradient Ablation}
\begin{table}[t]
    \centering
    \caption{Ablation study of different gradient coordination strategies. Editing-disruption metrics and watermark recovery accuracy are reported. 
    Best performance is marked in \textbf{bold}.}
    \label{tab:gradient_ablation}
    \small
    \setlength{\tabcolsep}{3pt}
    \renewcommand{\arraystretch}{1.15}

    \resizebox{\columnwidth}{!}{%
    \begin{tabular}{@{}lccccccc@{}}
        \toprule

        \multirow{2}{*}{Method}
        & \multicolumn{5}{c}{Editing Disruption}
        & \multicolumn{2}{c}{Watermark BitAcc$\uparrow$ (\%)} \\

        \cmidrule(lr){2-6}
        \cmidrule(lr){7-8}

        &
        PSNR$\downarrow$
        & SSIM$\downarrow$
        & CDS$\downarrow$
        & \shortstack{Type I(\%)}
        & \shortstack{DSR(\%)}
        &\hspace*{5pt} \shortstack{$I'_{\mathrm{usable}}$}
        & Geom. \\

        \midrule

        \texttt{Weighted Sum}
        & \textbf{17.12}
        & \textbf{0.47}
        & 0.08
        & 26.0
        & 67.0
        & \hspace*{5pt}93.6
        & \textbf{87.6} \\

        \shortstack[l]{Global Projection}
        & 17.32
        & 0.48
        & \textbf{0.03}
        & 26.5
        & 66.0
        & \hspace*{5pt}98.9
        & 86.7\\

        SFGC (Ours)
        & 17.21
        & \textbf{0.47}
        & \textbf{0.03}
        & \textbf{27.0}
        & \textbf{72.0}
        & \hspace*{5pt}\textbf{99.0}
        & 86.5\\

        \bottomrule
    \end{tabular}%
    }
\end{table} 

\cref{tab:gradient_ablation} compares weighted summation, global gradient projection, and SFGC. 
Compared with weighted summation, global projection greatly improves watermark recovery, increasing usable BitAcc from 93.6\% to 98.9\%, and reduces CDS from 0.08 to 0.03. 
However, its DSR decreases slightly from 67.0\% to 66.0\%, suggesting that a single global projection may remove some useful local directions for editing disruption.
Weighted Sum achieves the highest geometric BitAcc of 87.6\% because it directly combines the gradients without projecting the perturbation gradient. 
Since geometric robustness is mainly provided by perturbation optimization, the projection operations in Global Projection and SFGC slightly reduce geometric BitAcc to 86.7\% and 86.5\%, respectively, but this decrease remains acceptable.

SFGC improves this trade-off through local spatial-frequency coordination. Compared with global projection, SFGC lowers PSNR from 17.32 to 17.21 dB and SSIM from 0.48 to 0.47, while increasing the Type-I rate from 26.5\% to 27.0\% and DSR from 66.0\% to 72.0\%. 
At the same time, usable BitAcc remains almost unchanged, increasing from 98.9\% to 99.0\%. 
These results show that local coordination provides a clear gain in editing disruption over global projection without sacrificing watermark recovery.

\subsubsection{Mask Ablation}

\cref{tab:watermark_purification_ablation} evaluates the effects of the watermarking domain and the perturbation-mask design.
We first compare random and adaptive high-frequency masks under low-frequency watermark embedding. 
The random mask has the same density as the adaptive mask, so the comparison mainly reflects the choice of mask locations.
Compared with the random mask, the adaptive mask lowers PSNR from 16.71 to 15.89 dB and increases the Type-I rate from 36.5\% to 44.0\%, while also improving both usable BitAcc values from 85.0\% to 88.8\%. 
This shows that the gain does not come from mask density alone. 
Selecting high-frequency locations with weaker watermark residuals is important for reducing interference between the perturbation and the watermark.

The full-high mask produces slightly stronger disruption, with a PSNR of 15.84 dB and a Type-I rate of 46.5\%, but it causes a clear drop in watermark recovery to 81.7\%. 
This result shows that perturbing all high-frequency locations can overwrite or interfere with watermark residuals.
In contrast, the adaptive mask maintains comparable editing disruption while preserving better watermark recovery.

We further compare low-frequency and full-frequency watermark embedding with the same adaptive perturbation strategy. 
Low-frequency embedding achieves higher usable BitAcc values of 88.8\%, compared with 82.6\% for full-frequency embedding, while maintaining similar editing disruption and CDS. 
Its geometric BitAcc is also higher, at 89.5\% versus 87.3\%. 
These results support the use of low-frequency watermark embedding together with an adaptive high-frequency mask that selects locations with weak watermark residuals.

\begin{table}[h]
    \centering
    \caption{Ablation study of the watermarking domain and perturbation-mask design. Low-Freq. and Full-Freq. denote low- and full-frequency watermark embedding, respectively. 
    The random mask has the same density as the adaptive mask. Lower PSNR, SSIM, and CDS values indicate stronger editing disruption, while higher Type-I rate, \(I_{\mathrm{usable}}'\), and Geom. values indicate better performance. \(I_{\mathrm{usable}}'\) denotes watermark BitAcc over usable edited outputs, and Geom. denotes BitAcc under geometric attacks. 
    Best performance is marked in \textbf{bold}.}
    \label{tab:watermark_purification_ablation}
    \scriptsize
    \setlength{\tabcolsep}{2.5pt}
    \renewcommand{\arraystretch}{1.15}

    \resizebox{\columnwidth}{!}{%
    \begin{tabular}{@{}clcccccc@{}}
        \toprule

        \multicolumn{2}{c}{Mask Configuration}
        & \multicolumn{4}{c}{Editing Disruption}
        & \multicolumn{2}{c}{Watermark BitAcc$\uparrow$ (\%)} \\
        
        \cmidrule(lr){1-2}
        \cmidrule(lr){3-6}
        \cmidrule(lr){7-8}
        
        Watermarking mask
        & Perturbation mask
        & PSNR$\downarrow$
        & SSIM$\downarrow$
        & CDS$\downarrow$
        & Type I (\%)
        & \hspace*{5pt}\shortstack{$I'_{\mathrm{usable}}$}
       % & \shortstack{$I''_{\mathrm{usable}}$}
        & \hspace*{6pt}Geom. \\

        \midrule

        & Random mask
        & 16.71
        & 0.44
        & \textbf{0.08}
        & 36.5
        & \hspace*{5pt}85.0
        % & 87.3
        & \hspace*{6pt}93.5\\

        \textbf{\multirow{1}{*}{Low-Freq.}}
        & Full-high mask
        & \textbf{15.84}
        & \textbf{0.43}
        & \textbf{0.08}
        & \textbf{46.5}
        & \hspace*{5pt}\hspace*{5pt}81.7
        % & 85.8
        & \hspace*{6pt}\textbf{94.1} \\

        & \textbf{Adaptive mask}
        & 15.89
        & \textbf{0.43}
        & \textbf{0.08}
        & 44.0
        & \hspace*{5pt}\textbf{88.8}
        % & \textbf{88.7}
        & \hspace*{6pt}89.5 \\

        \midrule
        Full-Freq.
        & Adaptive mask
        & 16.72 
        & 0.45
        & 0.09
        & 45.0
        & \hspace*{5pt}82.6
        % & 87.1
        & \hspace*{6pt}87.3 \\

        \bottomrule
    \end{tabular}%
    }
\end{table}

\end{document}